%% file: main.tex
\documentclass[10pt]{article}

\usepackage{memgist}
\usepackage{wrapfig}
\usepackage{booktabs}
\usepackage{xcolor}
\usepackage{float}
\IfFileExists{ragged2e.sty}{\usepackage{ragged2e}}{%
  \providecommand{\justifying}{\rightskip=0pt\leftskip=0pt\parfillskip=0pt plus 1fil}%
}

\input{macros}

\begin{document}

% ============================================================================
% Title & Authors (Metis / MemT-1.0 / MemOnce flagship report header)
% ============================================================================
\vspace*{-43pt}
\makememgisttitle
{\textcolor{memgistheading}{MemGist:} Towards Autonomous Hybrid Memory\\[1pt]for Large Language Models}
{%
\textbf{Kaining Liu}\textsuperscript{1}\quad
\textbf{Wuqiang Zheng}\textsuperscript{2}\quad
\textbf{Xiang Yu}\textsuperscript{1}\quad
\textbf{Wenjie Wang}\textsuperscript{1,$\dagger$}\quad
\textbf{Sunhao Dai}\textsuperscript{$\dagger$}\\[1.5pt]
\textbf{Xinyu Lin}\textsuperscript{3}\quad
\textbf{Siqi Wu}\textsuperscript{4}\quad
\textbf{Yang Zhang}\textsuperscript{3}\quad
\textbf{Fuli Feng}\textsuperscript{1}\quad
\textbf{Xiangnan He}\textsuperscript{1,$\dagger$}%
}
{%
\textsuperscript{1}University of Science and Technology of China \quad
\textsuperscript{2}Nanyang Technological University\\[1pt]
% \textsuperscript{3}Renmin University of China\\[1pt] 
\textsuperscript{3}National University of Singapore \quad
\textsuperscript{4}University of Missouri--Columbia%
}
{\begin{NoHyper}\let\thefootnote\relax\footnotetext{\textsuperscript{$\dagger$}Corresponding authors.}\end{NoHyper}}
\vspace{-6pt}

% ============================================================================
% Abstract Card with Metadata Footer (Metis / MemT-1.0 / MemOnce style)
% ============================================================================
% \begin{memgistabstract}
% \begin{center}
% {\normalsize\bfseries\color{memgistblue}Abstract}
% \end{center}
% \vspace{-3pt}
% {\small
% \input{sections/00_abstract}
% \par\vspace{8pt}
% \noindent\textbf{Date:} December 2026 \quad$\cdot$\quad
% \textbf{Correspondence:} \pending{email@institution.edu}\\
% \noindent\textbf{Code \& Artifacts:} \url{https://github.com/KainingLiu/MemGist}
% }
% \end{memgistabstract}

\begin{memgistabstract}[top=5pt, bottom=5pt, before skip=2pt, after skip=7pt]
{\centering\normalsize\bfseries\color{memgistheading}Abstract\par}

{\small

\setstretch{1.02}
\input{sections/00_abstract}

\par\vspace{1pt}{\color{memgistborder}\hrule height .45pt}\vspace{3pt}
\noindent\textcolor{memgistnavy}{\textbf{Correspondence:}} \texttt{wenjiewang96@gmail.com}, \texttt{sunhaodai@gmail.com}, \texttt{xiangnanhe@gmail.com}\\
\noindent\textbf{Date:} December 2026 \quad$\cdot$\quad
\textbf{Code \& Artifacts:} \url{https://github.com/KainingLiu/MemGist}
}
\end{memgistabstract}

% ============================================================================
% Main Sections
% ============================================================================
\input{sections/01_introduction}
\input{sections/02_architecture}
\input{sections/03_training}
\input{sections/04_experiments}

\input{sections/05_analysis}
\input{sections/06_related_discussion}
\input{sections/07_conclusion}
% ============================================================================
% References
% ============================================================================
\bibliographystyle{unsrtnat}
\bibliography{refs}

% ============================================================================
% Appendix
% ============================================================================
\clearpage
\appendix
\input{sections/A_appendix}

\end{document}

%% file: macros.tex
\newcommand{\memgist}{MemGist}

\newcommand{\tokstore}{\texttt{<store>}}
\newcommand{\tokrecall}{\texttt{<recall>}}

\newcommand{\mbank}{\mathcal{M}}                      % Episodic latent memory bank
\newcommand{\yx}[1]{#1}
\newcommand{\wq}[1]{#1}

\newif\ifshowpending
\showpendingtrue

\newtcolorbox{promptbox}[1]{
    enhanced,
    breakable,
    width=\linewidth,
    colback=white,
    colframe=memgistborder,
    colbacktitle=memgistlight,
    coltitle=memgistnavy,
    fonttitle=\small\bfseries,
    fontupper=\small,
    halign title=center,
    halign=justify,
    title={#1},
    boxrule=0.45pt,
    arc=2pt,
    left=10pt,
    right=10pt,
    top=6pt,
    bottom=6pt,
    toptitle=4pt,
    bottomtitle=4pt,
    before skip=0pt,
    after skip=0pt,
    before upper={
        \justifying
        \setlength{\parindent}{0pt}
        \setlength{\parskip}{3pt}
    },
    before lower={
        \justifying
        \setlength{\parindent}{0pt}
        \setlength{\parskip}{3pt}
    },
    fontlower=\small
}

\newcommand{\pvar}[1]{\textit{\textless#1\textgreater}}
\newcommand{\sunhao}[1]{#1}

%% file: sections/00_abstract.tex
% Memory is foundational for large language models (LLMs) to evolve into long-horizon agents, whereas simply expanding the context window is constrained by computational overhead and performance degradation over long sequences.
% S1: Importance of LLM memory
The growing use of large language models (LLMs) in long-term interactions and long-horizon agentic tasks calls for efficient and reliable memory mechanisms.
% S2: Native memory
Recent work has explored native memory architectures that integrate memory operations into the LLM's own computation, enabling efficient and end-to-end trainable memory management.
% S3: Two limitations
However, existing native memory architectures often suffer from information loss due to latent compression and limited adaptability due to predefined memory management strategies.
% S4: Propose MemGist
To address these challenges, we propose MemGist, a native memory architecture featuring hybrid memory representations and autonomous memory management.
% S5: Hybrid
% MemGist compresses historical information into the hidden states of selected memory tokens while retaining the corresponding verbatim text, balancing efficiency and information fidelity.
MemGist encodes historical information into contextualized hidden states of selected memory tokens that serve both as compact working representations and as native indices for retrieving paired verbatim text, balancing efficiency and information fidelity.
% S6: Autonomous
Through dedicated memory tokens, MemGist autonomously determines what to retain, when to recall latent memories, and when to retrieve verbatim details, enabling adaptive memory management across diverse scenarios.
% External memory systems struggle to compress interaction histories efficiently, incurring substantial retrieval and re-encoding overhead; moreover, repeated conversions between internal semantics and discrete text gradually accumulate errors and sever end-to-end optimization gradients.
% Native memory approaches compress histories directly into internal states, yet fixed-capacity designs are prone to forgetting and interference, scalable variants remain limited to passive writing and static selection, and lossy compression struggles to preserve exact details.
% To address these limitations, we posit that a comprehensive memory architecture for LLMs should satisfy three principles---\textbf{nativity}, \textbf{autonomy}, and \textbf{heterogeneity}---and accordingly build \textbf{\themis{}}, a unified memory architecture. \themis{} introduces two action tokens, \tokstore{} and \tokrecall{}, into the vocabulary and fully reuses the model's own parameters for memory reading and writing: within the model's internal continuous space, it pairs an expandable vector memory bank with a fixed-capacity working memory to achieve native storage and constant-overhead reading; during reading, it actively filters information worth retaining and integrates multi-step retrieval into autoregressive generation, endowing the model with autonomous memory read--write control; and during reasoning, it reuses native attention to retrieve verbatim source text on demand for detail verification, achieving heterogeneous complementarity between implicit memory and explicit text.
% S7: Training
Through three stages of supervised fine-tuning, MemGist progressively learns to encode and utilize latent memories, autonomously manage memory storage and recall, and retrieve verbatim details when needed. We then employ reinforcement learning to further explore and refine memory management strategies.
% Trained end-to-end through a four-stage pipeline, \themis{} outperforms existing native memory methods across multiple public benchmarks, matches or surpasses mainstream external memory systems at lower computational cost, and matches or exceeds full-context baselines on several long-dialogue and personalization tasks.
% As history length grows, the model maintains low latency and stable performance, while demonstrating sustained scaling potential as training data increases.
% S8: Effectiveness and efficiency
Across diverse benchmarks, MemGist outperforms other native memory architectures. With a 128K-token history, MemGist achieves a $3.66\times$ decoding speedup over the full KV cache baseline. Further analysis also shows that MemGist exhibits strong contextualized recall capabilities. These results demonstrate the effectiveness and efficiency of MemGist in long-term memory tasks.

%% file: sections/01_introduction.tex
% \noindent\begin{minipage}{\linewidth}
%     \centering
%     \vspace{-4pt}
%     \includegraphics[width=0.95\linewidth]{figures/MemGist-intro-performance.pdf}
%     \vspace{-4pt}
%     \captionof{figure}{\textbf{Left:} Motivation of MemGist. MemGist integrates memory operations into the LLM's native computation. Inspired by human memory, MemGist combines compact latent representations with verbatim text to balance efficiency and fidelity, while enabling the model to autonomously decide what to store, when to recall, and when to retrieve verbatim details. \textbf{Right:} TODO.}
%     \label{fig:intro}
% \end{minipage}
% \vspace{4pt}

\noindent\begin{minipage}{\linewidth}
    \centering
        \includegraphics[width=0.85\linewidth]{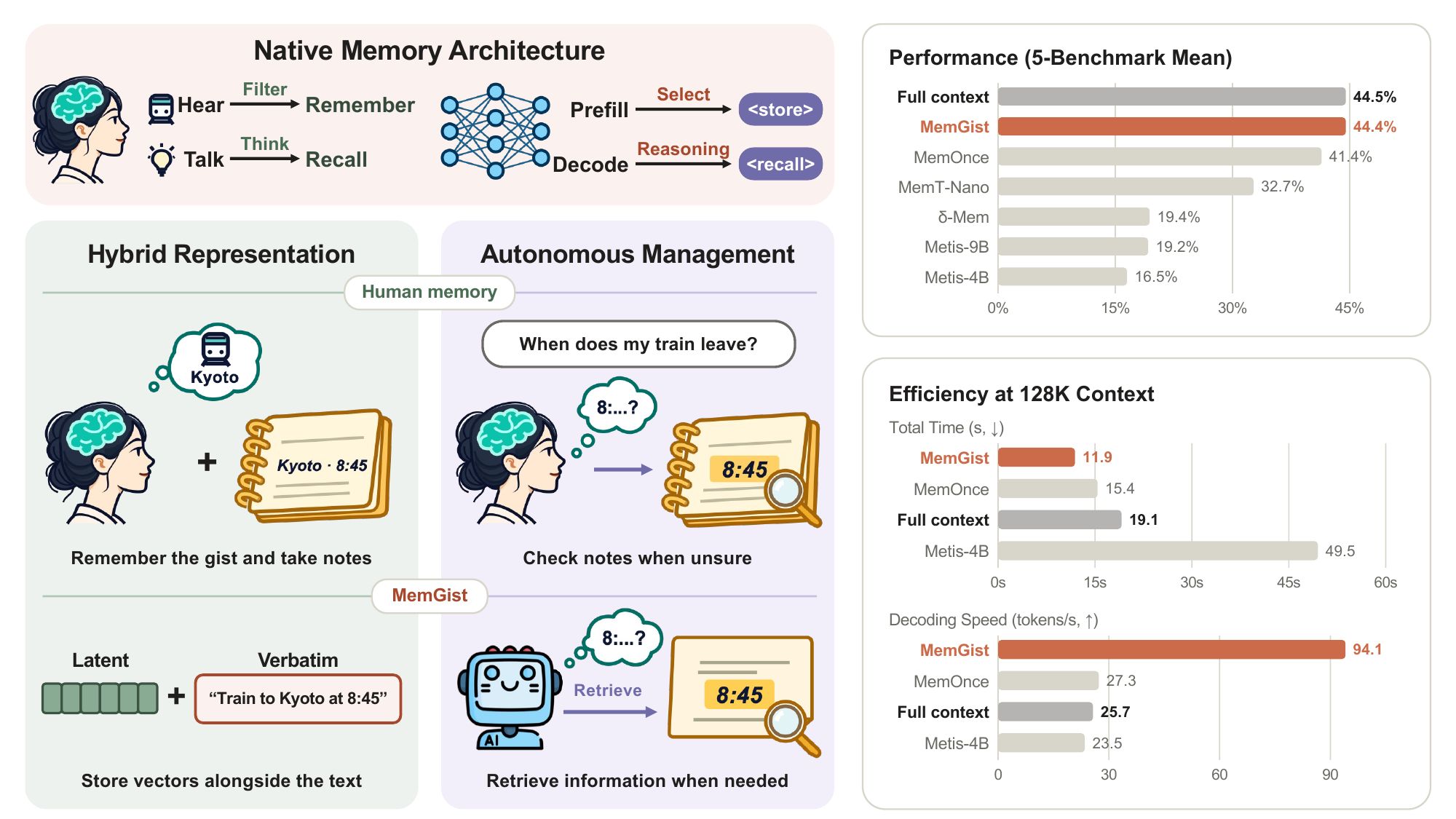}
    \vspace{-4pt}
    \captionof{figure}{\textbf{Left:} Motivation of MemGist. MemGist integrates memory operations into the LLM's native computation. Inspired by human memory, MemGist combines compact latent representations with verbatim text to balance efficiency and fidelity, while enabling the model to autonomously decide what to store, when to recall, and when to retrieve verbatim details. \textbf{Right:} \yx{Performance and efficiency.  MemGist outperforms existing native memory baselines and achieves lower latency and faster decoding than full-context inference.}}
    \label{fig:intro}
\end{minipage}
\par\vspace{4pt}

\section{Introduction}
\label{sec:intro}

% Why we need memory architecture
As large language models (LLMs) are increasingly deployed in applications ranging from personalized assistants~\cite{personalagentsurvey, alpsbench, jarvisbench} to autonomous agents undertaking long-horizon engineering tasks~\cite{swebenchpro, terminalbench, clbench}, the demand for effectively processing and utilizing longer contexts continues to grow~\cite{memgpt, memorysurvey}.
However, in Transformer-based LLMs with full attention, both the GPU memory required to store the KV cache and the computational cost of attending to historical tokens at each decoding step grow linearly with context length. These challenges motivate the development of memory mechanisms for LLMs that enable efficient storage and utilization of historical information.

Many existing approaches rely on external memory systems~\cite{rag, memgpt, mem0}, which segment or summarize interaction histories into textual entries, store them in external databases, and retrieve relevant content to augment the input context during inference. However, as interaction histories grow, memory management and retrieval costs increase, while retrieval quality may deteriorate. In particular, indexing isolated text segments confines external retrievers to surface semantics and misses broader contextual associations. Moreover, differences in representation spaces and optimization objectives between external memory systems and LLMs can introduce semantic misalignment and hinder end-to-end optimization. To address these limitations, recent studies~\cite{metis,delta-mem,memonce} have explored native memory architectures, which integrate memory operations into the LLM's own computation without relying on auxiliary retrieval models. By leveraging the model's internal representations and computational mechanisms, native memory offers a promising direction for efficient, end-to-end trainable memory management.

Despite these advances, existing native memory architectures still face two major challenges. (1) \textbf{Information Loss.} Existing approaches typically compress historical information into compact latent representations, such as memory matrices or embeddings. While computationally efficient, such compression can discard fine-grained details, such as exact dates, numerical values, and original wording. Such information loss limits the model's ability to accurately recall fine-grained details during inference. (2) \textbf{Limited Adaptability.} Existing native memory architectures often rely on predefined strategies to determine when and how memory is accessed. However, information needs can vary substantially across queries and even evolve throughout the reasoning process. For instance, answering a multi-hop question may require recalling additional information based on intermediate reasoning results, while verifying a specific fact may demand access to precise textual details~\cite{musique}. Such dynamic information needs are difficult to accommodate with fixed memory access strategies.

% P4 Our method
To address these challenges, we draw inspiration from how humans manage their memories. Humans naturally combine internal memory with external records, autonomously recalling relevant information and consulting these records when necessary. Inspired by this observation, we propose \textbf{MemGist}, a native memory architecture featuring hybrid memory representations and autonomous memory management, as illustrated in Figure~\ref{fig:intro}. MemGist stores both latent vectors and the verbatim details for a trade-off between efficiency and fidelity. During prefilling, MemGist compresses historical information into the hidden states of special \texttt{<store>} tokens and autonomously determines which information to retain. During decoding, MemGist autonomously generates special \texttt{<recall>} tokens to recall relevant latent memories and integrates them directly into its native attention computation. When latent representations provide insufficient information, MemGist can further retrieve the corresponding verbatim text to recover fine-grained details. Because \texttt{<store>} states are encoded over the surrounding context, they naturally form contextualized memory indices that directly guide accurate verbatim retrieval. By embedding these memory operations directly into the LLM's computational processes, MemGist enables autonomous memory management while balancing memory efficiency and information fidelity.

% Training
To equip MemGist with autonomous hybrid memory capabilities, we adopt a progressive, multi-stage training strategy. Through end-to-end supervised learning, the model progressively learns to encode and utilize latent memories, selectively retain and autonomously recall relevant information, and supplement latent memories with verbatim evidence when necessary. We further employ \yx{reinforcement learning to enable the model to refine its memory management strategies through exploration based on task feedback. }
% cost-aware reinforcement learning to enable the model to refine its memory management strategies through exploration, balancing task performance against memory access costs.

% Results
We evaluate MemGist on a diverse set of memory-intensive benchmarks spanning different history lengths and tasks ranging from fine-grained factual recall to implicit preference modeling. MemGist demonstrates consistent advantages across these tasks, outperforming existing native memory architectures. In terms of efficiency, MemGist reduces end-to-end latency by 38\% and delivers a $3.66\times$ decoding speedup over the full-context baseline at 128K context. We further investigate the training dynamics and internal mechanisms of MemGist, demonstrating predictable scaling in latent memory learning, progressive gains across training stages, strong native contextualized indexing and long-horizon retention, adaptive storage and on-demand contextualized recall during reasoning, as well as the complementarity between latent and verbatim memories. 

% Our main contributions are summarized as follows:
% \begin{itemize}
    % \item We introduce MemGist, a native hybrid memory architecture that unifies latent and verbatim memory through shared representations and retrieval mechanisms, enabling autonomous memory storage and utilization within the LLM's native computation.
    % \item We develop a progressive training framework that derives memory supervision from the model's own information gaps and further optimizes autonomous memory management through cost-aware reinforcement learning.
    % \item We demonstrate the effectiveness of MemGist across diverse memory-intensive benchmarks, outperforming existing native memory architectures and even surpassing full-context baselines. \textcolor{red}{[TODO: Efficiency and further analyses.]}
% \end{itemize}

Our main contributions are summarized as follows:
\begin{itemize}
    \item \textbf{Native Hybrid Memory.} To reconcile computational efficiency with information fidelity, we unify compact latent representations and verbatim text within the LLM's native computation, where latent states not only compress historical gist but also serve as \emph{contextualized memory indices} for retrieving fine-grained verbatim evidence without external retrievers.
    \item \textbf{Native Autonomous Memory Management.} Moving beyond static, predefined memory access rules, we internalize memory storage, latent recall, and verbatim retrieval into the model's own computation, enabling the LLM to autonomously filter salient information and perform on-demand, contextualized retrieval as information needs evolve during reasoning.
    \item \textbf{Self-Guided Progressive Training.} To overcome the lack of explicit supervision for memory actions, we develop a progressive training framework that derives supervision directly from the model's own information gaps and \yx{refines autonomous memory management via reinforcement learning.}
    % optimizes the accuracy--efficiency trade-off via cost-aware reinforcement learning.
    \item \textbf{Empirical Advantages and Mechanistic Insights.} Across five long-term memory benchmarks, \memgist{} outperforms existing native memory architectures and achieves a $3.66\times$ decoding speedup over full-context inference at 128K context, while in-depth analyses validate its predictable training scaling, contextualized indexing and long-horizon retention, adaptive read--write dynamics, and latent--verbatim synergy.
\end{itemize}

%% file: sections/02_architecture.tex
\section{The MemGist Architecture}
\label{sec:architecture}

\begin{figure}[t]
  \centering
  \includegraphics[width=\textwidth]{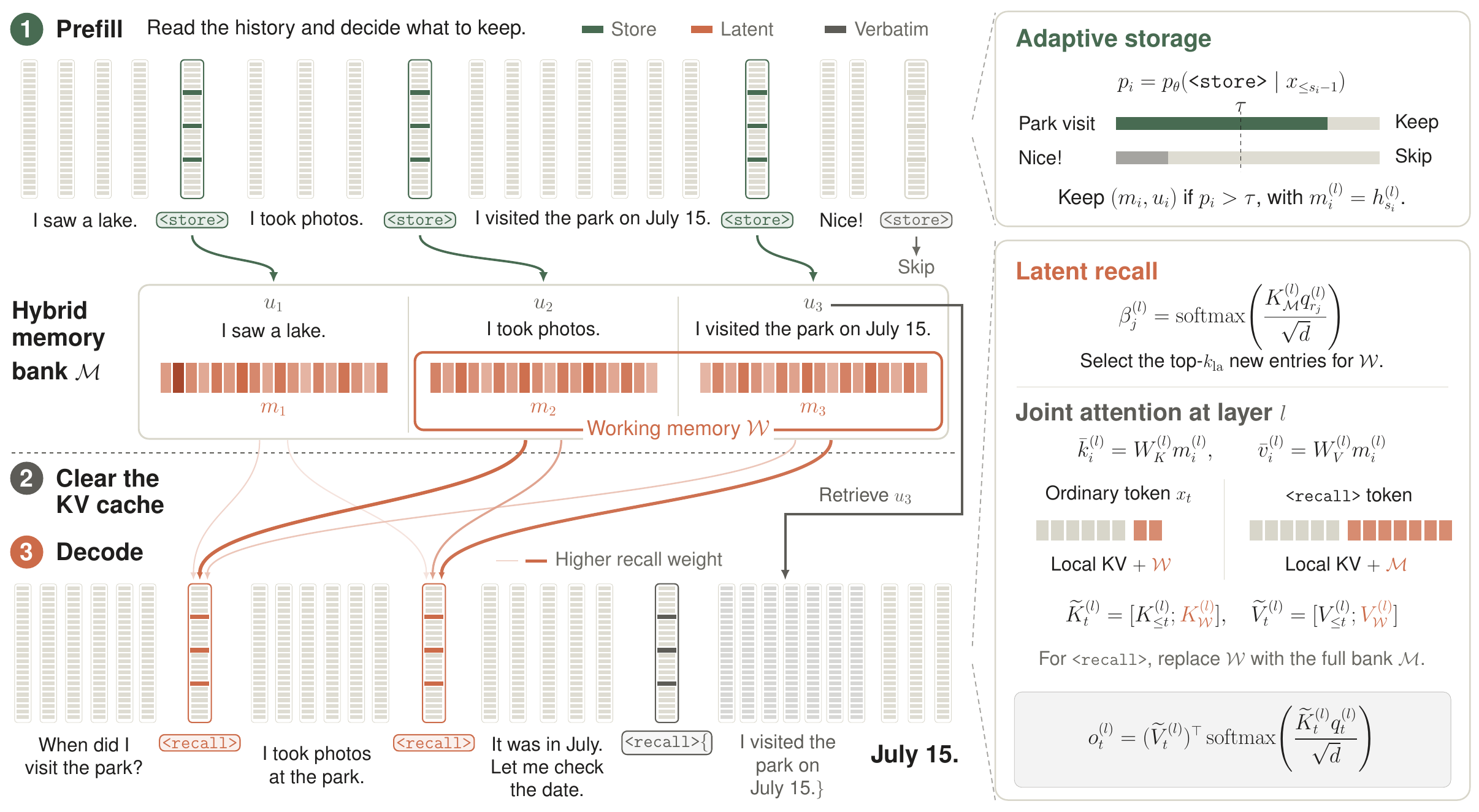}
  \caption{Overview of the MemGist architecture. During prefilling, MemGist autonomously determines which information to retain through its native computation and stores the hidden states of selected \texttt{<store>} tokens alongside their corresponding text spans in the hybrid memory bank. During decoding, MemGist autonomously generates \texttt{<recall>} tokens to retrieve relevant latent representations into working memory, whose projected keys and values are concatenated with the local KV cache for joint attention. When finer details are needed, MemGist can also actively retrieve the associated verbatim text to supplement its reasoning.}
  \label{fig:architecture}
\end{figure}

As illustrated in Figure~\ref{fig:architecture}, MemGist integrates memory storage and utilization into the LLM's native computation. At its core is a hybrid memory bank (Sec.~\ref{sec:memory_bank}) that pairs compact latent representations with their corresponding verbatim text spans, enabling efficient memory utilization while preserving fine-grained details.

During prefilling (Sec.~\ref{sec:memory_storage}), we insert special \texttt{<store>} tokens at predefined text boundaries as candidate storage positions. The model autonomously determines whether to retain the hidden states of each \texttt{<store>} token together with its associated text span in the memory bank. During decoding (Sec.~\ref{sec:memory_utilization}), the model autonomously generates \texttt{<recall>} tokens to retrieve relevant latent representations into working memory, which augments the local KV cache through native attention projections. When additional details are needed, the model can further trigger verbatim retrieval, leveraging the rankings from recent latent recalls to select relevant text spans and incorporate them directly into the decoding context.

\subsection{Preliminaries}
\label{sec:preliminaries}

\paragraph{Causal Self-Attention and KV Cache.}
Consider a Transformer-based LLM~\cite{transformers} with $L$ layers and hidden dimension $d$. Let $h_t^{(l)} \in \mathbb{R}^d$ denote the input hidden state at token position $t$ in layer $l$. The query, key, and value are
\begin{equation}
    q_t^{(l)} = W_Q^{(l)}h_t^{(l)}, \quad k_t^{(l)} = W_K^{(l)}h_t^{(l)}, \quad v_t^{(l)} = W_V^{(l)}h_t^{(l)},
\end{equation}
where $W_Q^{(l)}, W_K^{(l)}, W_V^{(l)} \in \mathbb{R}^{d \times d}$ are learnable projection matrices.

During inference, each self-attention layer caches the keys and values of the tokens processed so far. At position $t$, the local KV cache consists of two matrices,
\begin{equation}
    K_{\leq t}^{(l)} = [k_1^{(l)}, \ldots, k_t^{(l)}]^\top, \quad V_{\leq t}^{(l)} = [v_1^{(l)}, \ldots, v_t^{(l)}]^\top.
\end{equation}
Each token attends to itself and all preceding tokens in the current context. The attention weights $\alpha_t^{(l)}$ and output $o_t^{(l)}$ are
\begin{equation}
    \alpha_t^{(l)} = \operatorname{softmax}\left(\frac{K_{\leq t}^{(l)}q_t^{(l)}}{\sqrt{d}}\right), \quad o_t^{(l)} = \bigl(V_{\leq t}^{(l)}\bigr)^\top \alpha_t^{(l)}.
    \label{eq:attention}
\end{equation}
The remaining operations in layer $l$, including the output projection, residual connections, and feed-forward network, transform the attention output and layer input into $h_t^{(l+1)}$. The KV cache thus serves as token-level memory.

\paragraph{Autoregressive Generation.}
Given a sequence $x_{\leq t} = (x_1, \ldots, x_t)$, let $h_t^{\mathrm{out}} \in \mathbb{R}^d$ denote the final hidden state obtained by normalizing $h_t^{(L+1)}$ before the language modeling head. The distribution over the vocabulary $\mathcal{V}$ is
\begin{equation}
    p_\theta(\cdot \mid x_{\leq t}) = \operatorname{softmax}\left(W_{\mathrm{LM}}h_t^{\mathrm{out}}\right),
    \label{eq:decode}
\end{equation}
where $W_{\mathrm{LM}} \in \mathbb{R}^{|\mathcal{V}| \times d}$ is the output projection matrix. The model selects the next token $x_{t+1}$ from this distribution and appends it to the sequence.

\subsection{Hybrid Memory Bank}
\label{sec:memory_bank}

To reduce the cost of storing long histories while preserving information fidelity, we introduce our \textbf{hybrid memory bank}. We compress historical information into the hidden states of a small number of special tokens and retain associated text spans in off-GPU storage to preserve fine-grained details.

During prefilling, we insert a \texttt{<store>} token at each candidate storage position (\textit{e.g.,} the end of a sentence or paragraph). Let $s_i$ denote the sequence index of the $i$-th \texttt{<store>} token in the augmented input and $\mathcal{L}_{\mathrm{mem}}$ the set of layers that read and write memory. The latent representation $m_i$ consists of the input hidden states of this token at the memory layers,
\begin{equation}
    m_i = \bigl(m_i^{(l)}\bigr)_{l \in \mathcal{L}_{\mathrm{mem}}}, \qquad m_i^{(l)} = h_{s_i}^{(l)}.
    \label{eq:latent_entry}
\end{equation}
We pair each latent representation $m_i$ with its corresponding verbatim text span $u_i$ to form a hybrid memory entry $(m_i,u_i)$. The collection of retained memory entries constitutes the hybrid memory bank $\mathcal{M}$.

% For a history of $T$ tokens, the retained latent states occupy $\mathcal{O}(|\mathcal{L}_{\mathrm{mem}}|\,|\mathcal{M}|\,d)$ space on the GPU, where $|\mathcal{M}|$ is the number of retained entries and is typically much smaller than $T$.

\subsection{Adaptive Memory Storage}
\label{sec:memory_storage}

\paragraph{Memory Encoding.}
To bound the local KV cache size during memory construction, we partition the input sequence into consecutive segments of bounded length. Within each segment, we insert a \texttt{<store>} token at the end of each sentence and paragraph identified by rules based on terminal punctuation and line breaks. 

We sequentially prefill each segment. To preserve the original text encoding, we mask \texttt{<store>} tokens from the attention of all other tokens and keep the positional indices of the original text unchanged. During prefilling, we directly extract the hidden states in Eq.~\eqref{eq:latent_entry} and pair them with $u_i$ to form a candidate entry $(m_i,u_i)$.

\paragraph{Autonomous Memory Selection.}
We use the native LM head to decide which candidates to retain. For each \texttt{<store>} token at position $s_i$, we apply Eq.~\eqref{eq:decode} to $h_{s_i - 1}^{\mathrm{out}}$, normalizing over the text vocabulary and \texttt{<store>}. The resulting storage probability is
\begin{equation}
    p_i = p_\theta(\texttt{<store>} \mid x_{\leq s_i - 1}).
    \label{eq:store_prob}
\end{equation}
We retain candidates whose storage probabilities exceed a threshold $\tau$. Formally, the memory bank is
\begin{equation}
    \mathcal{M} = \{(m_i, u_i) \mid p_i > \tau\}.
    \label{eq:memory_selection}
\end{equation}

\subsection{Autonomous Memory Utilization}
\label{sec:memory_utilization}

\paragraph{Latent Memory Recall.}
After prefilling the history, we discard the local KV cache while retaining the hybrid memory bank $\mathcal{M}$. During autoregressive decoding, the model can autonomously trigger latent memory recall by generating a special \texttt{<recall>} token. The recalled latent representations are added to an initially empty working memory $\mathcal{W}$, where subsequent tokens can directly attend to them.

At each memory layer $l \in \mathcal{L}_{\mathrm{mem}}$, we use the native KV projections to compute a memory key $\bar{k}_i^{(l)}$ and value $\bar{v}_i^{(l)}$ for each latent memory representation $m_i$,
\begin{equation}
    \bar{k}_i^{(l)} = W_K^{(l)}m_i^{(l)}, \quad \bar{v}_i^{(l)} = W_V^{(l)}m_i^{(l)}.
    \label{eq:memory_kv}
\end{equation}
We stack the resulting keys and values into matrices $K_{\mathcal{M}}^{(l)}, V_{\mathcal{M}}^{(l)} \in \mathbb{R}^{|\mathcal{M}|\times d}$. For a \texttt{<recall>} token at position $r_j$, we then compute a distribution over the retained entries,
\begin{equation}
    q_{r_j}^{(l)} = W_Q^{(l)}h_{r_j}^{(l)}, \qquad \beta_{j}^{(l)} = \operatorname{softmax}\left(\frac{K_{\mathcal{M}}^{(l)}q_{r_j}^{(l)}}{\sqrt{d}}\right).
    \label{eq:memory_recall}
\end{equation}

We sequentially visit the memory layers and select the top-$k_{\mathrm{la}}$ entries according to $\beta_{j}^{(l)}$ among those not yet in $\mathcal{W}$. Each selected entry is immediately added to $\mathcal{W}$ with its latent representations across all memory layers.

\paragraph{Latent Memory Utilization.}
For an ordinary token $x_t$, we calculate the working memory keys and values $K_{\mathcal{W}}^{(l)}, V_{\mathcal{W}}^{(l)}$ using Eq.~\eqref{eq:memory_kv}, then concatenate them with the local KV cache
\begin{equation}
    \widetilde K_t^{(l)} = [K_{\leq t}^{(l)}; K_{\mathcal{W}}^{(l)}], \quad \widetilde V_t^{(l)} = [V_{\leq t}^{(l)}; V_{\mathcal{W}}^{(l)}].
    \label{eq:wm_kv}
\end{equation}
Following Eq.~\eqref{eq:attention}, the model jointly attends to the local context and working memory,
\begin{equation}
    o_t^{(l)} = \bigl(\widetilde V_t^{(l)}\bigr)^\top \operatorname{softmax}\left(\frac{\widetilde K_t^{(l)}q_t^{(l)}}{\sqrt{d}}\right).
    \label{eq:wm_attention}
\end{equation}

To access information outside the selected subset, each \texttt{<recall>} token performs a soft read over the entire latent memory bank. For these tokens, we evaluate Eq.~\eqref{eq:wm_attention} with
\begin{equation}
    \widetilde K_t^{(l)} = [K_{\leq t}^{(l)}; K_{\mathcal{M}}^{(l)}], \quad \widetilde V_t^{(l)} = [V_{\leq t}^{(l)}; V_{\mathcal{M}}^{(l)}].
    \label{eq:full_kv}
\end{equation}
Thus, even entries outside working memory can contribute to the current recall output. The selected entries remain directly accessible to subsequent tokens.

\paragraph{Verbatim Retrieval.}
To address recurring information needs across recent latent recalls, the model can autonomously retrieve verbatim text by generating the \texttt{<recall>\{...\}} action. We prioritize memory entries that consistently receive high relevance scores across recall steps and memory layers. Specifically, we aggregate the retrieval rankings from the $R$ most recent latent recalls using weighted Reciprocal Rank Fusion (RRF)~\cite{rrf}
\begin{equation}
    S(i) = \sum_{r=1}^{R} \sum_{l \in \mathcal{L}_{\mathrm{mem}}} \frac{\gamma^{r-1}}{\kappa + \operatorname{rank}_r^{(l)}(i)},
    \label{eq:rrf}
\end{equation}
where $\operatorname{rank}_r^{(l)}(i)$ denotes the rank of memory entry $i$ at layer $l$ during the $r$-th most recent recall, $\gamma \in (0,1]$ controls temporal decay, and $\kappa > 0$ is a smoothing constant. We retrieve the top-$k_{\mathrm{ve}}$ distinct verbatim text spans according to $S(i)$.

\paragraph{Verbatim Memory Utilization.}
We directly insert the retrieved spans into the current sequence as supplementary textual evidence and incrementally prefill them to extend the local KV cache. Subsequent tokens can attend to the retrieved text alongside the local context and working memory.

\subsection{Complexity Analysis}
\label{sec:complexity}

We analyze the storage and computational complexity of MemGist in comparison with full-context inference. Let $T$ denote the history length and $L_m$ the number of memory layers.

\paragraph{Storage Complexity.} Full-context inference maintains the KV cache of all historical tokens, requiring $\mathcal{O}(LTd)$ GPU memory. By retaining only the selected latent representations at memory layers and storing verbatim content outside GPU memory, MemGist reduces the GPU memory required to $\mathcal{O}(L_m|\mathcal{M}|d)$, where $|\mathcal{M}| \ll T$ and $L_m < L$.

\paragraph{Computational Complexity.} During prefilling, segment-wise processing reduces the local self-attention complexity from $\mathcal{O}(LT^2d)$ to $\mathcal{O}(LTCd)$, where $C$ denotes the maximum segment length. During decoding, full-context inference incurs an attention cost of $\mathcal{O}(LTd)$ per token for accessing historical information. In contrast, MemGist accesses only the working memory for ordinary tokens, requiring $\mathcal{O}(L_m|\mathcal{W}|d)$ computation. The full memory bank is accessed only when the model autonomously triggers a latent recall, incurring $\mathcal{O}(L_m|\mathcal{M}|d)$ computation. Similarly, verbatim content is re-encoded only upon explicit retrieval. This enables MemGist to dynamically allocate computation according to its memory needs.

%% file: sections/03_training.tex
\section{Multi-Stage Training of MemGist}
\label{sec:training}

To progressively equip MemGist with autonomous hybrid memory capabilities, we adopt a four-stage training curriculum. Through supervised fine-tuning, we first train the model to encode and utilize latent memories, which form the foundation of subsequent memory operations (Sec.~\ref{sec:latent_memory_learning}). We then introduce adaptive memory storage and autonomous latent recall (Sec.~\ref{sec:adaptive_memory_learning}), followed by verbatim retrieval to supplement missing details (Sec.~\ref{sec:hybrid_memory_learning}). \sunhao{Finally, we employ reinforcement learning under predefined memory access budgets to further refine autonomous memory management} (Sec.~\ref{sec:rl}).

\subsection{Latent Memory Learning}
\label{sec:latent_memory_learning}

We begin with latent memory learning, as latent representations form the foundation of MemGist. To simplify the training objective, we initially focus on two fundamental capabilities: compressing historical information into compact latent representations and utilizing these representations to perform downstream tasks.

Specifically, during memory encoding, we bypass the memory selection mechanism in Eq.~\eqref{eq:memory_selection} and retain all candidate memory entries in the memory bank $\mathcal{M}$. We further disable autonomous memory recall and make all latent memories directly accessible to the model by setting $\mathcal{W} = \{m_i \mid (m_i,u_i) \in \mathcal{M}\}$.

Given a training sample $(x,q,y)$, where $x$ denotes the input history, $q$ the query, and $y$ the ground-truth response, the model first encodes $x$ into latent memories and discards the entire historical KV cache. It then generates a response to $q$ conditioned on the latent memories. We optimize the model using the standard supervised fine-tuning objective
\begin{equation}
    \mathcal{L}_{\mathrm{SFT}} = -\sum_{t=1}^{|y|} \log p_\theta(y_t \mid y_{<t}, q, \mathcal{W}).
    \label{eq:sft}
\end{equation}
By minimizing $\mathcal{L}_\text{SFT}$, the model jointly learns to encode and utilize historical information without explicit supervision on the latent representations.

\subsection{Adaptive Memory Learning}
\label{sec:adaptive_memory_learning}

Building upon the fundamental latent memory capabilities acquired in the previous stage, we further introduce adaptive memory storage, sparse memory recall, and autonomous recall triggering.

\paragraph{Adaptive Memory Storage.}
To enable gradient propagation through the binary storage decisions in Eq.~\eqref{eq:memory_selection}, we adopt the Gumbel-Sigmoid method~\cite{gumbelsigmoid, gumbelsoftmax} to obtain a differentiable storage gate $g_i \in (0,1)$ for each candidate memory entry. To encourage selective storage under a limited memory budget, we introduce a one-sided budget penalty
\begin{equation}
    \mathcal{L}_{\mathrm{budget}} = \max\left(0, \frac{1}{N}\sum_{i=1}^{N}g_i - \rho\right),
    \label{eq:budget_loss}
\end{equation}
where $N$ denotes the number of candidate memory entries and $\rho$ is the target storage budget. This objective penalizes excessive storage while allowing the model to adapt its storage rate to the information density of the input. We gradually decrease $\rho$ throughout training to encourage increasingly selective memory storage.

Furthermore, to prevent premature saturation of the storage gates and the resulting vanishing gradients, we introduce a regularization term
\begin{equation}
    \mathcal{L}_{\mathrm{reg}} = \frac{1}{N}\sum_{i=1}^{N}\left[\max(0, |z_i| - \delta)\right]^2, \quad z_i = \log\frac{p_i}{1-p_i},
    \label{eq:storage_reg}
\end{equation}
where $\delta$ controls the regularization margin.

\paragraph{Sparse Memory Recall.}
We gradually transition from full access to latent memories in the previous stage to sparse top-$k$ recall through soft-to-hard annealing. Specifically, we initially relax the discrete memory selection by constructing each working memory slot as a weighted combination of candidate latent memories
\begin{equation}
    \widetilde{m} = \sum_i w_i m_i, \qquad w_i = \frac{(\beta_{t,i}^{(l)})^{1/\tau_r}}{\sum_j (\beta_{t,j}^{(l)})^{1/\tau_r}},
    \label{eq:soft_recall}
\end{equation}
where $\beta_{t,i}^{(l)}$ at recall position $t=r_j$ is the $i$th component of $\beta_j^{(l)}$, the relevance score of memory entry $i$ in Eq.~\eqref{eq:memory_recall}, and $\tau_r$ controls the sharpness of the selection distribution. We progressively decrease $\tau_r$ during training and gradually approach hard top-$k$ selection.

\paragraph{Autonomous Recall Triggering.}

\begin{wrapfigure}{r}{0.63\textwidth}
    \vspace{-10pt}
    \centering
    \includegraphics[width=\linewidth]{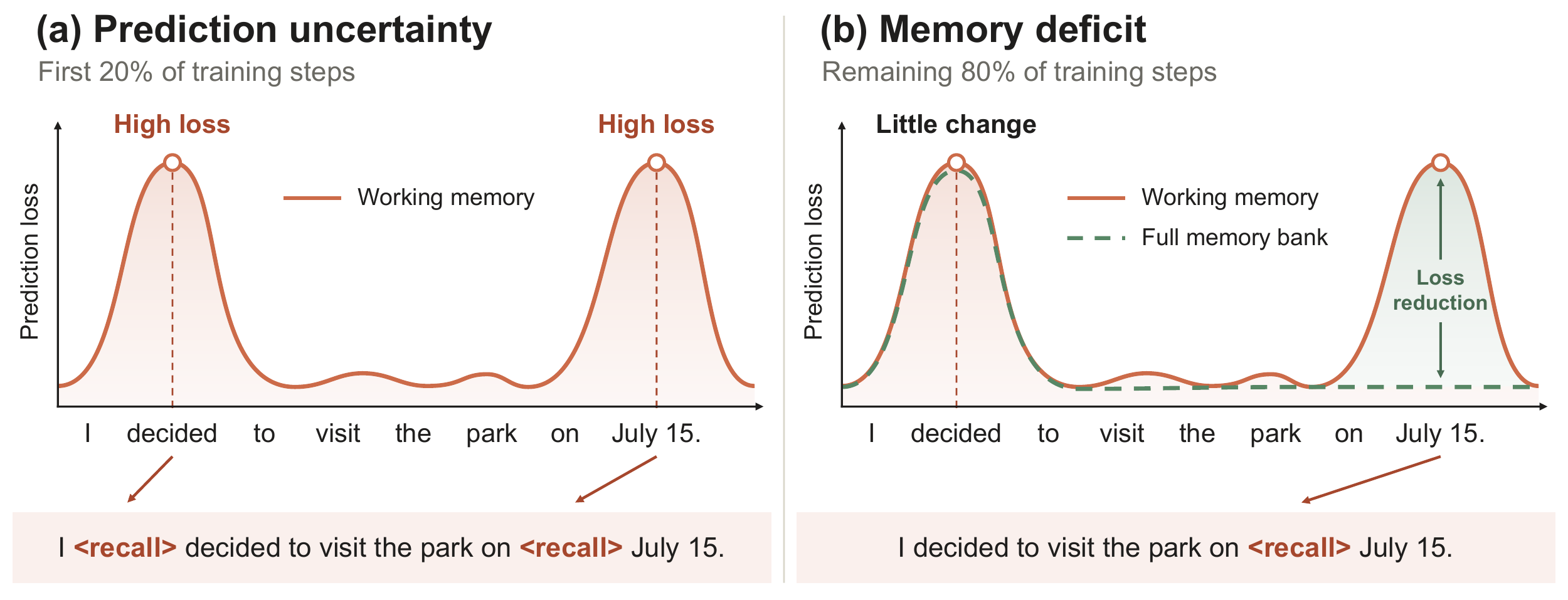}
    \caption{Illustration of autonomous recall triggering. (a) Recall insertion based on prediction uncertainty. (b) Recall insertion based on the prediction loss difference between working memory and the full memory bank.}
    \label{fig:recall_triggering}
    \vspace{-10pt}
\end{wrapfigure}
Since ground-truth responses contain no explicit annotations of when to recall, we leverage the model's own prediction uncertainty to identify positions where additional memory access may be beneficial and dynamically construct supervision for autonomous recall triggering.

As illustrated in panel (a) of Figure~\ref{fig:recall_triggering}, during the first 20\% of training steps, we identify positions where the model struggles to predict subsequent tokens. Specifically, given the ground-truth response $y$, we perform a forward pass to compute the prediction loss of each token
\begin{equation}
    \ell_t = -\log p_\theta(y_t \mid y_{<t}, q, \mathcal{W}).
    \label{eq:token_loss}
\end{equation}
We then prioritize positions with high prediction losses over subsequent tokens, where additional memory access may help reduce prediction uncertainty. We greedily insert \texttt{<recall>} tokens at these positions under a predefined recall budget.

However, high prediction uncertainty may also arise from linguistic variability unrelated to memory access. As illustrated in panel (b) of Figure~\ref{fig:recall_triggering}, during the remaining 80\% of training steps, we therefore identify positions where prediction uncertainty can be specifically reduced by accessing additional memories. We compute the token-level prediction losses under two conditions: access to the current working memory $\mathcal{W}$ and full access to all latent memories in $\mathcal{M}$. The resulting loss difference is
\begin{equation}
    \Delta\ell_t = \ell_t^{\mathrm{WM}} - \ell_t^{\mathrm{Full}},
    \label{eq:recall_deficit}
\end{equation}
where $\ell_t^{\mathrm{WM}}$ denotes using current working memory, $\ell_t^{\mathrm{Full}}$ denotes using the full memory bank. A larger positive $\Delta\ell_t$ indicates a greater potential benefit from accessing additional memories. We therefore tentatively insert \texttt{<recall>} tokens at positions with the largest loss differences under the same recall budget. We further verify each candidate insertion by evaluating whether it reduces the subsequent prediction loss.

We subsequently use the augmented response as the new supervision target in Eq.~\eqref{eq:sft}, explicitly supervising the generation of \texttt{<recall>} tokens alongside the original response tokens.

\paragraph{Training Objective.}
The overall training objective for this stage is
\begin{equation}
    \mathcal{L}_{\mathrm{adaptive}} = \mathcal{L}_{\mathrm{SFT}} + \lambda_b\mathcal{L}_{\mathrm{budget}} + \lambda_r\mathcal{L}_{\mathrm{reg}},
    \label{eq:adaptive_loss}
\end{equation}
where $\lambda_b$ and $\lambda_r$ are weighting coefficients. This objective enables the model to jointly learn which information to store and which memories to recall without explicit memory-level supervision.

\subsection{Hybrid Memory Learning}
\label{sec:hybrid_memory_learning}

\begin{wrapfigure}{r}{0.68\textwidth}
    \vspace{-14pt}
    \centering
    \includegraphics[width=\linewidth]{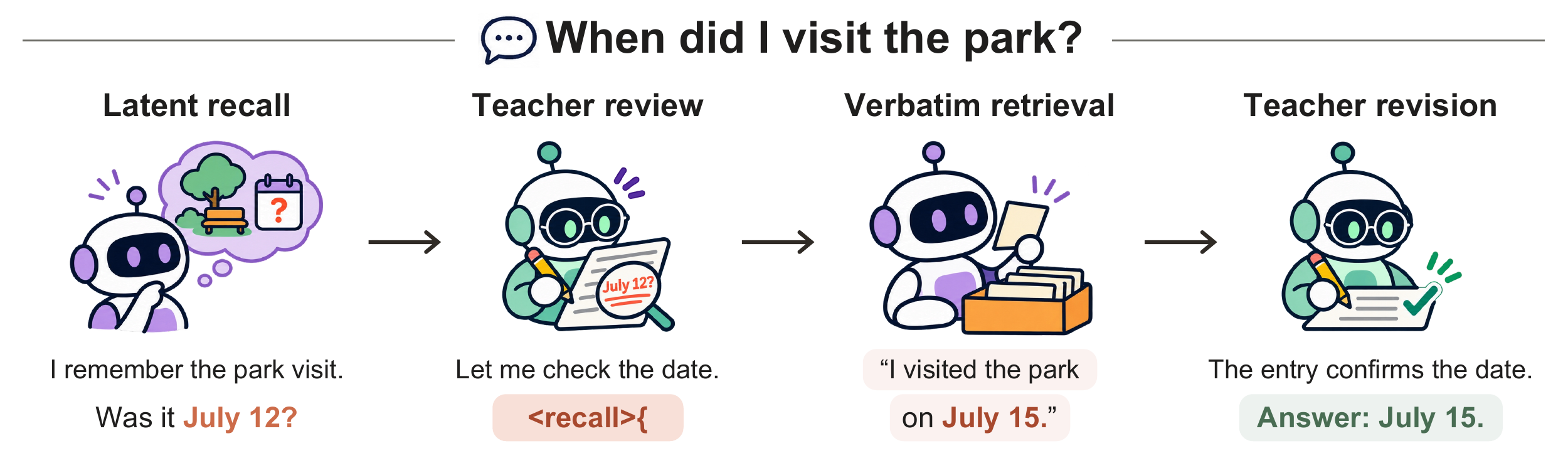}
    \caption{Illustration of hybrid memory learning data construction.}
    \label{fig:hybrid_memory_learning}
    \vspace{-14pt}
\end{wrapfigure}

Building upon the latent memory capabilities, we further introduce verbatim memory to compensate for information loss during latent compression. In this stage, we train the model to autonomously trigger verbatim retrieval and jointly utilize latent and verbatim memories for response generation.

Following the same principle as during adaptive memory learning, we derive supervision for verbatim retrieval from the model's own memory deficiencies. As illustrated in Figure~\ref{fig:hybrid_memory_learning}, we first sample trajectories from the model using only latent memory. A teacher model with full history information then identifies cases where the model successfully recalls the relevant events but fails to recover precise details and annotates the positions requiring verbatim retrieval. The model subsequently performs verbatim retrieval at these positions, and the teacher completes the reasoning and corrects the response based on the retrieved evidence. We use the resulting trajectories as supervision targets for fine-tuning.

\subsection{Autonomous Memory Policy Learning}
\label{sec:rl}

While supervised training equips the model with both latent and verbatim memory capabilities, determining when and how frequently to access memory remains challenging. We further employ reinforcement learning to optimize autonomous memory utilization in different scenarios. 
% by balancing response quality and memory access costs.

% We design a cost-aware reward that encourages the model to retrieve additional information only when necessary. Specifically, we evaluate the correctness of the final response using either rule-based evaluation or an LLM judge, depending on the task. We further introduce penalties for excessive latent recalls, verbatim retrieval, and prolonged reasoning. The overall reward is defined as
% \begin{equation}
%     R = \max\left(0, R_{\mathrm{acc}} - C_{\mathrm{cost}}\right),
%     \label{eq:rl_reward}
% \end{equation}
% where $R_{\mathrm{acc}}$ denotes the response accuracy reward. We penalize each verbatim retrieval while allowing latent recalls and reasoning tokens within predefined budgets. This design encourages the model to rely on compact latent memories whenever sufficient and retrieve verbatim evidence when necessary for accurate and efficient responses.

% We optimize the model using GRPO~\cite{deepseekmath, deepseek-r1} under the reward formulation.

\yx{We use an outcome-based reward $R_{\mathrm{acc}}$ that evaluates the correctness of the final response via either rule-based exact matching or an LLM judge, depending on the task. Under predefined budgets on latent recalls, verbatim retrievals, and reasoning length, we optimize the model with GRPO~\cite{deepseekmath, deepseek-r1}. Driven directly by final task accuracy, this stage enables the model to adaptively coordinate latent recalls and on-demand verbatim retrieval across diverse reasoning scenarios.}

%% file: sections/04_experiments.tex
\begingroup
\setlength{\emergencystretch}{1em}
\setlength{\parskip}{3pt}
\setlength{\intextsep}{5pt}
\section{Experiments}
% \subsection{Long-Term Conversational Memory}
\input{tables/4.2_main_results}
\subsection{Experimental Setup}
\label{sec:eval-setup}
\paragraph{Benchmarks.}
We evaluate \memgist{} on five benchmarks for long-term conversational memory, namely LoCoMo~\cite{locomo}, LoCoMo-Plus~\cite{locomo-plus}, LongMemEval-S~\cite{longmemeval}, PersonaMem~\cite{personamem}, and PersonaMem-v2~\cite{personamem-v2}. LoCoMo evaluates factual recall, temporal reasoning, and multi-hop inference across turns. LoCoMo-Plus probes inference from indirect conversational cues. LongMemEval-S assesses how well models retain and use information across sessions. \yx{PersonaMem evaluates dynamic user profiling and personalized response selection as user preferences evolve over time. PersonaMem-v2 further emphasizes implicit user personas conveyed across long interactions, requiring models to select the response best aligned with a user's underlying preferences.} \wq{For PersonaMem and PersonaMem-v2, we} \yx{evaluate on 500 questions randomly sampled with
stratification across question categories and } \wq{report multiple-choice accuracy. For all other benchmarks, we employ DeepSeek-V4.1-Flash-1017~\cite{deepseek-flash} as an LLM judge. More details are shown in Appendix~\ref{appn:evaluation}.}
% PersonaMem-v2 asks models to select the response that best reflects a user's preferences.

\paragraph{Baselines.}
% We compare \memgist{}, built on Qwen3.5-4B~\cite{qwen35}, with nine baselines in two groups. Four provide the model with explicit text, and five encode the history in latent representations.
\yx{We compare \memgist{} with nine baselines, including a full-context baseline, three external memory systems, and five native memory architectures.}

\noindent\textbf{(1) External memory.}
% Full context supplies the entire conversation at question time. BM25 RAG and Dense RAG retrieve passages by lexical matching and Qwen3 embedding similarity, respectively. Mem0~\cite{mem0} extracts and consolidates facts from earlier conversations, then retrieves relevant facts for each question.
\yx{BM25 RAG~\cite{rag} retrieves relevant passages by lexical matching. Mem0~\cite{mem0} extracts and consolidates facts from earlier conversations and retrieves relevant entries for each query. LightMem~\cite{lightmem} performs lightweight topic-based filtering and offline consolidation for efficient memory-augmented generation.} \wq{All external methods use the same backbone as MemGist.}

\noindent\textbf{(2) Native memory.}
$\delta$-Mem~\cite{delta-mem} updates an associative memory matrix using the delta rule. Metis-4B and Metis-9B~\cite{metis} compress the history into fixed-size matrices and read them through attention. MemT-Nano~\cite{memt} updates a fixed-capacity memory as it processes successive documents. MemOnce~\cite{memonce} converts selected final-layer hidden states into per-layer key and value caches for inference. \yx{All native memory baselines belong to the Qwen3.5 model family: we use the officially released checkpoints of Metis-4B and MemOnce trained on Qwen3.5-4B, Metis-9B trained on Qwen3.5-9B, and MemT-Nano trained on Qwen3.5-35B-A3B, while $\delta$-Mem is evaluated with Qwen3.5-4B as its backbone. For a fair comparison of native memory compression, all native memory baselines discard the raw historical KV cache after reading the history and answer solely from their compressed memory representations.}
\vspace{-5pt}

\wq{
\paragraph{Implementation Details.}
We implement MemGist with Qwen3.5-4B~\cite{qwen35} as the backbone. To incorporate memory at different depths of the model, we select the 7th, 15th, and 23rd layers as memory layers. Details of the training data are provided in Appendix~\ref{appn:data}. We train on 64, 96, 80, and 72 NVIDIA A100 GPUs in Stages~1--4, respectively, with eight additional GPUs for judging in Stage~4. We measure inference efficiency on a single NVIDIA A800 GPU. MemGist performs autonomous memory retrieval during reasoning, while baselines follow their default inference configurations. We additionally provide a controlled comparison under matched reasoning budgets in Appendix~\ref{app:matched-reasoning}. 
}

\subsection{Main Results}

\wq{
\textbf{MemGist achieves the best overall performance among native memory architectures.} Across benchmarks spanning diverse history lengths and memory requirements, 
% MemGist achieves an average score of 44.48, outperforming the strongest native memory baseline, MemOnce, by 3.10 points. 
MemGist outperforms the strongest native memory baseline (MemOnce) by \yx{7.4}\% in average score. 
With thinking enabled, MemGist achieves a mean accuracy of 44.44\%, nearly matching the 44.49\% achieved by the full-context baseline with thinking disabled. These results suggest that compact latent representations, complemented by on-demand access to verbatim details, can preserve task-relevant information and support effective memory utilization without retaining the full historical KV cache.
}

\wq{
\textbf{MemGist excels at recalling fine-grained details.} MemGist achieves the highest scores among native memory architectures on LoCoMo and LongMemEval-S, both of which place substantial demands on the accurate recall of specific facts and events from long interaction histories. We attribute this advantage to two complementary aspects of our memory architecture. First, compared with fixed-size memory matrices used in methods such as Metis, the dynamically growing memory bank of MemGist allows individual latent memories to be stored separately, potentially reducing interference between historical events. Second, compared with methods that rely solely on latent representations, such as MemOnce, MemGist can retrieve verbatim text to recover fine-grained details that may be lost during latent compression.
}

\wq{
\textbf{MemGist demonstrates strong memory utilization capabilities.} On LoCoMo-Plus, which emphasizes the application of historical information to subsequent tasks, MemGist outperforms even external memory systems. This advantage may stem from the native integration of memory storage and utilization into the model's own computation. By operating within a shared representation space, native memory architectures enable the model to directly incorporate historical information into its reasoning process, mitigating potential semantic discrepancies between external retrieval and downstream reasoning. Furthermore, the autonomous memory management of MemGist allows the model to dynamically adjust memory access as its reasoning progresses, facilitating the integration of relevant historical information at intermediate reasoning steps.
}

\subsection{Efficiency Analysis}
\label{sec:query-cost}

We further evaluate the inference efficiency of \memgist{} and baseline methods across different history lengths. For each of the ten LoCoMo dialogues, we randomly select one question and extend its history with other relevant content (i.e., dialogues and interviews from other sources) to construct inputs of 4K, 16K, 64K, and 128K tokens, resulting in 40 inputs in total. We compare \memgist{} with full-context inference, Mem0, MemOnce, and Metis-4B on a single NVIDIA A800 (80\,GB) GPU. For each input, we measure end-to-end latency from tokenization and memory construction through the 128th generated token, and report the median of five runs after warmup. We then report the median across inputs at each history length. To further assess the practical efficiency of MemGist, we also compare it against full-context inference accelerated by vLLM~\cite{vllm}.

\begin{figure}[th]
\centering
\includegraphics[width=0.95\linewidth, trim={0cm 3cm 0cm 2cm}, clip]{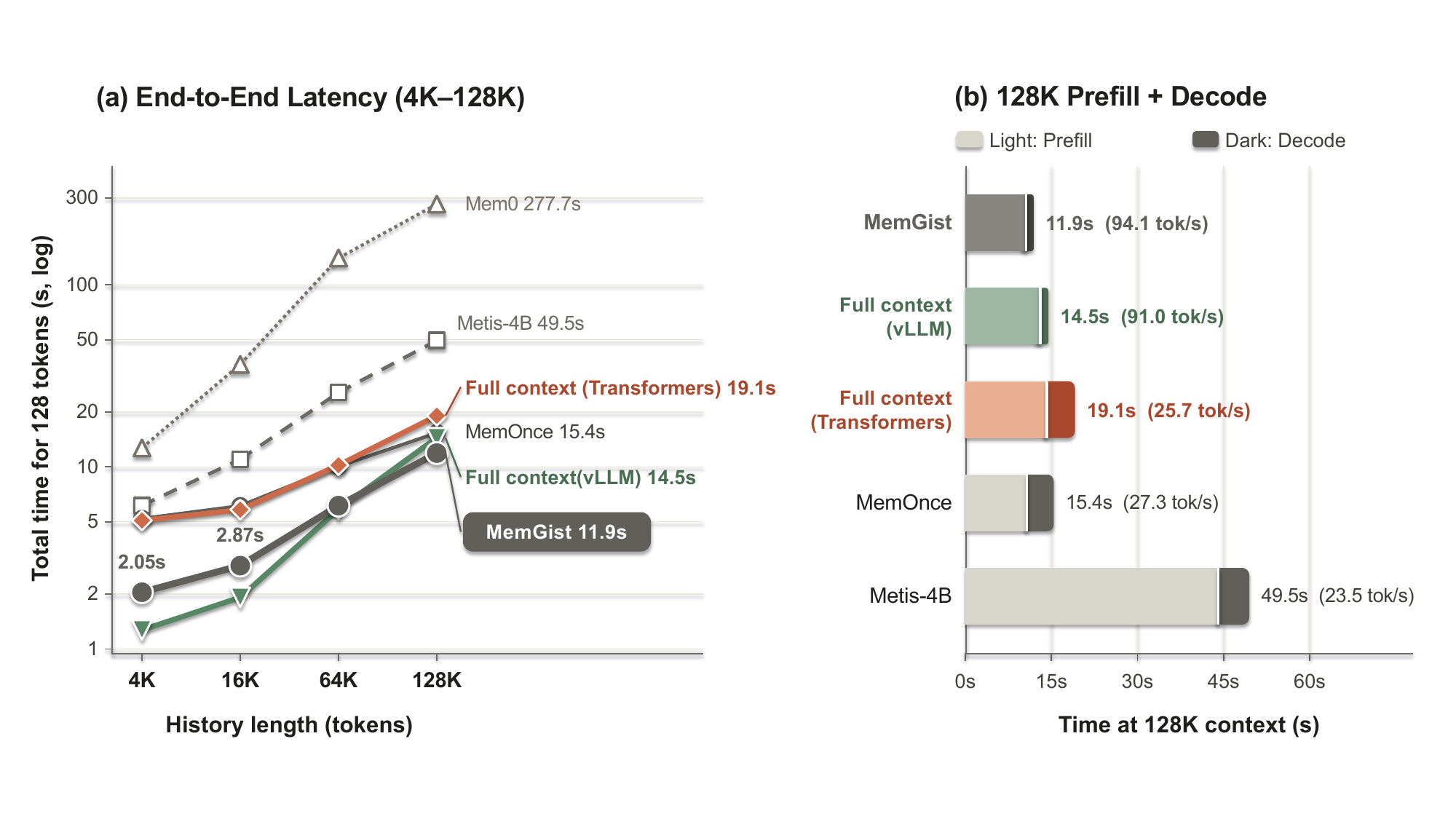}
\caption{\textbf{Inference efficiency comparison across memory architectures.} (a) End-to-end latency for generating 128 tokens from 4K to 128K context lengths (log scale). (b) Breakdown of prefill and decoding latency (128K).}
\label{fig:table3_efficiency}
\end{figure}

\wq{
\textbf{MemGist consistently achieves the lowest end-to-end latency across history lengths.} As shown in Figure~\ref{fig:table3_efficiency}(a), MemGist has the lowest end-to-end latency among the evaluated methods implemented within the Transformers framework for histories ranging from 4K to 128K tokens. At 128K tokens, MemGist reduces latency by approximately 38\% compared with the full-context baseline (11.9\,s vs.\ 19.1\,s). It also outperforms the evaluated native memory baselines and avoids the substantial memory extraction overhead observed in Mem0 (277.7\,s). Even when the full-context baseline uses an inference acceleration engine, MemGist remains faster at the 128K-token history length.
}

\begin{figure}[th]
\centering
\includegraphics[width=.95\linewidth, trim={0cm 4.5cm 0cm 3cm}, clip]{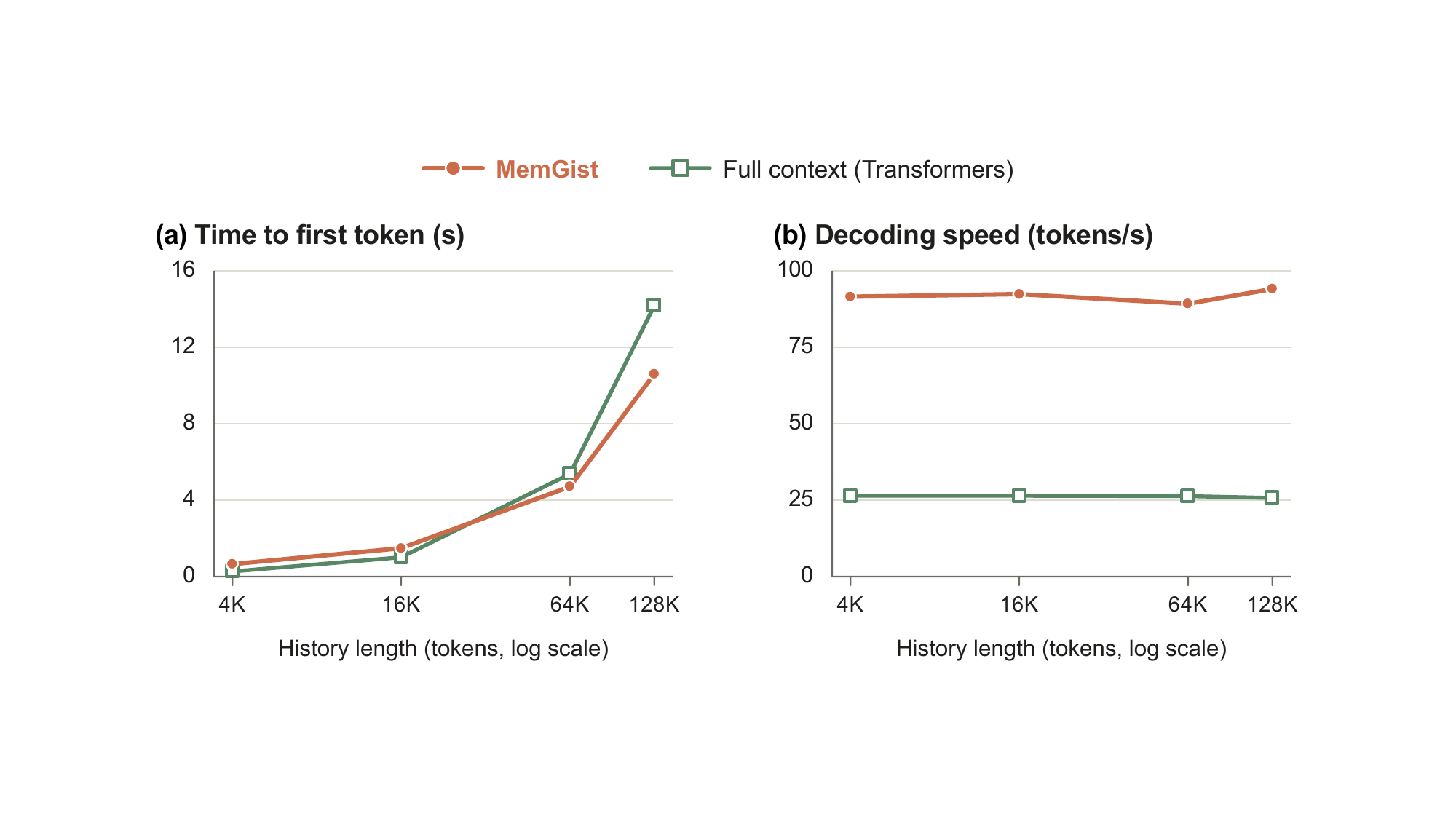}
\caption{\textbf{Single-request runtime breakdown of \memgist{} versus the full-context baseline} across history lengths ($1\mathrm{K}=1{,}024$ tokens): (a) time to first token and (b) decoding throughput. For decoding rates and separate prefill measurements, see Table~\ref{tab:prefill_decode}.}
\label{fig:query-cost}
\end{figure}

\wq{
% Previous wording: \textbf{Decoding contributes most to the efficiency gains of MemGist.} Figures~\ref{fig:table3_efficiency}(b) and~\ref{fig:query-cost} break down the runtime into prefilling and decoding costs. During prefilling, MemGist processes the history in segments. This provides limited benefits for short histories, where memory construction can introduce additional overhead, but becomes more efficient at 128K tokens as the cost of full-context prefilling grows. The advantage is more pronounced during decoding. Most generated tokens access only the selected working memory alongside the local KV cache, rather than attending to the entire history. For a fixed generation length, the size of the working memory is constrained by the number of recall operations, reducing the dependence of decoding cost on history length. These results are consistent with the complexity analysis in Section~\ref{sec:complexity}.
% \textcolor{yellow!78!orange!82!black}
\textbf{Parallel Sparse Prefilling.} MemGist avoids quadratic all-to-all attention over long histories by confining textual attention to individual segments while routing cross-segment context through compact, causally masked memory entries. Although causal cross-segment memory might appear to force sequential segment-by-segment encoding, MemGist breaks this dependency by decoupling memory construction from memory selection. At each memory layer, candidate memory keys and values are projected directly from the layer's input hidden states at \texttt{<store>} positions, whereas retention decisions depend on final-layer representations. We therefore encode multiple segments in parallel. At every memory layer, all segments in a batch simultaneously project their candidate memories and attend causally to candidates from preceding segments, while final retention filtering is deferred until the entire history has been processed. A fused Triton attention kernel executes local textual attention and cross-segment memory attention under a single shared softmax. At 128K context, this design reduces time to first token (TTFT) by 25.2\% relative to full-context Transformers (10.60 vs.\ 14.17\,s).}

\wq{
\textbf{On-Demand Decoding.} During autoregressive generation, MemGist allocates memory computation on demand. Ordinary tokens attend only to the local KV cache and a small working memory, reserving full-bank access exclusively for \texttt{<recall>} tokens. Crucially, MemGist uses the backbone's native attention projections without an external retriever, allowing dynamic memory access within each of two static execution paths. Specifically, projected memory keys and values reside in preallocated GPU buffers, while working memory is tracked via a fixed-capacity index table and entry count updated in place upon each recall. Because tensor shapes and buffer addresses remain invariant across replays of each graph, we capture separate CUDA graphs for ordinary decoding and full-bank recall, keeping memory selection and index updates outside the graphs. Replaying these graphs reduces kernel launch overhead. MemGist sustains a nearly constant decoding throughput of 89.2--94.1 tokens/s from 4K to 128K context, reaching 94.1 tokens/s at 128K---$3.66\times$ that of full-context Transformers (25.7 tokens/s) and on par with full-context vLLM (91.0 tokens/s).
}

% \textbf{\memgist{} achieves consistently lower end-to-end latency and near-constant high decoding throughput as histories scale.} As shown in Figure~\ref{fig:table3_efficiency}(a), \memgist{} maintains the lowest total generation time across all context lengths from 4K to 128K. At 128K tokens, it cuts end-to-end latency by nearly 38\% relative to the full-context baseline (11.9\,s vs.\ 19.1\,s), while substantially outperforming native baselines and avoiding the severe extraction bottleneck of Mem0 (277.7\,s). Decomposing latency into prefilling and decoding reveals two complementary behaviors (Figures~\ref{fig:query-cost} and~\ref{fig:table3_efficiency}b). At shorter contexts (4K--16K), the full-context baseline reaches the first token slightly sooner by bypassing segmented memory construction, but as quadratic prefill costs escalate at 128K, \memgist{} overtakes it in time-to-first-token as well (10.6\,s vs.\ 14.2\,s). During decoding, attending solely to the compact working memory and local context enables \memgist{} to sustain a near-constant throughput exceeding 90~tokens/s across all history lengths---delivering a $3.66\times$ decoding speedup over the full-context baseline at 128K (94.1 vs.\ 25.7~tokens/s) and roughly $3.4\times$--$4.0\times$ over MemOnce and Metis-4B.

% \FloatBarrier

\par\endgroup
\begingroup
\setlength{\parskip}{4pt}

\subsection{Scaling Behavior in Latent Memory Learning}
\label{sec:scaling_native_memory}

\wq{As the first stage of our training curriculum, latent memory learning establishes the fundamental capabilities of native memory storage and utilization. To investigate how these capabilities scale with training, we examine both the validation loss and the model's ability to utilize stored memories. Specifically, we evaluate the model on the same validation set with and without access to latent memory, 
% using the reduction in prediction loss attributable to memory access as a measure of memory utilization.
and report the loss reduction as memory gain, \emph{i.e.,} $\mathcal{L}_{\text{empty bank}}-\mathcal{L}_{\text{with memory}}$.}

\begin{figure}[th]
\centering
\includegraphics[width=0.7\linewidth]{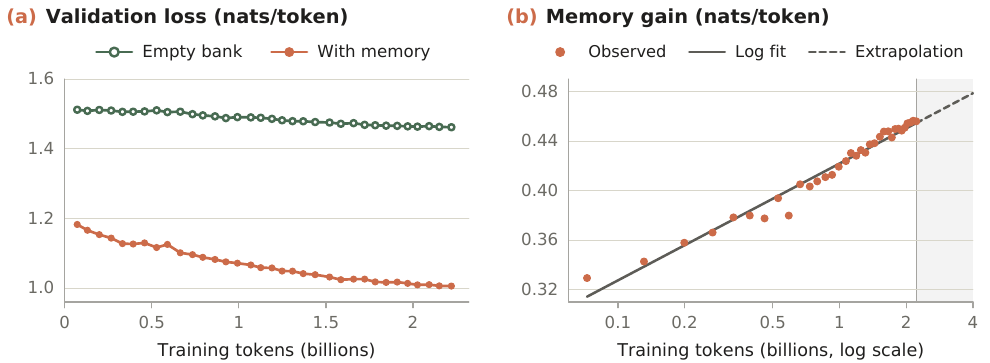}
\caption{\textbf{Validation loss and memory gain during latent memory learning.} (a) The validation loss dynamics with and without memory utilization. (b) The relative memory gain dynamics through the training process. The dashed extension beyond 2.22 billion tokens is an extrapolation.}
\label{fig:native_scaling}
\end{figure}

\wq{\textbf{The model's ability to utilize latent memory scales consistently with training.} From 72.6 million to 2.22 billion training tokens, validation loss decreases by 0.177 nats per token with memory access, compared with 0.050 without memory (Figure~\ref{fig:native_scaling}(a)). This widening difference indicates that later checkpoints benefit more from stored historical information. As shown in Figure~\ref{fig:native_scaling}(b), memory gain increases from 0.329 to 0.456 nats per token, a relative improvement of 38.4\%. Within the measured range, a logarithmic fit achieves $R^2=0.972$, with each doubling of training tokens associated with an approximately 0.028 nats per token increase in memory gain. These results suggest that scaling latent memory learning can further improve memory utilization and provide a stronger foundation for subsequent training stages.}

% \subsubsection{Memory Gain on Validation Data}
% Pre-training improves prediction even without memory. Does it also improve how the model uses stored history? At each of 34 Stage~1 checkpoints, we evaluate 128 examples twice, once with memory and once with the bank cleared. We define \emph{memory gain} as the reduction in validation loss from reading memory,
% \[
%   \mathcal{G}_{\mathrm{mem}}=\mathcal{L}_{\mathrm{empty}}-\mathcal{L}_{\mathrm{memory}}.
% \]

% Validation loss fell in both conditions (Figure~\ref{fig:native_scaling}a). From 72.6 million to 2.22 billion logged tokens, loss fell by 0.050 nats per token with an empty bank and by 0.177 with memory. The widening gap means that later checkpoints benefited more from access to stored history.

% Memory gain rose from 0.329 to 0.456 nats per token, an increase of 38.4\% (Figure~\ref{fig:native_scaling}b). Within the measured range, the logarithmic fit ($R^2=0.972$) implies that each doubling of training tokens added about 0.028 nats per token to the gain in this run.

% \FloatBarrier
\subsection{Performance Gains across Training Stages}
\label{sec:stage-comparison}

\begin{wraptable}{r}{0.35\linewidth}
  % \vspace{-12pt}
  \centering
  \caption{Performance across different training stages on LoCoMo and LoCoMo-Plus.}
  \label{tab:training-stages}
  \input{tables/ch45/stages}
  \vspace{-12pt}
\end{wraptable}

% Each stage answers the same 2,941 questions using its own memory operations. Stage~1 retains all candidate latent memories. Stage~2 adds selective storage, eight opening recalls and further recall during reasoning. Stage~3 adds access to source sentences. Stage~4 uses reinforcement learning with a recall limit and no per-action cost.
\wq{
To analyze the effect of each training stage, we further report the performance gain through different training stages. The results are shown in Table~\ref{tab:training-stages}.
}

\wq{
\textbf{Each training stage contributes to the development of memory capabilities.} After latent memory learning, MemGist already achieves strong performance on LoCoMo and LoCoMo-Plus, surpassing the external RAG baseline. This result shows that the model has acquired effective latent memory storage and utilization capabilities. Adaptive memory learning further improves the LoCoMo-Plus score by 9.22 points, suggesting that selective storage and recall can help the model use relevant memories for downstream tasks. Performance on LoCoMo decreases at this stage, potentially because the memory budget limits access to factual details, which are usually captured in text and are crucial to answering questions accurately. Hybrid memory learning subsequently improves performance on both benchmarks by enabling the model to retrieve verbatim details. Finally, autonomous memory policy learning further improves performance by allowing the model to explore memory management strategies through task feedback.
}

% Stage~3 improved on Stage~2 by 10.80 percentage points on LongMemEval-S and 5.26 on LoCoMo (Table~\ref{tab:training-stages}). Stage~4 corrected 178 LoCoMo answers but missed 109 that Stage~3 got right. It also gained four correct answers on LoCoMo-Plus and 14 on LongMemEval-S. PersonaMem-v2 was unchanged.
\par\endgroup

%% file: tables/4.2_main_results.tex
% % Verified from main1225/150 and judge1017/corrected/scores.csv, first pass.
% \begin{table}[!htbp]
% \centering\small
% \caption{\textbf{Answer accuracy on four memory benchmarks} (\%). Size refers to the backbone. Dashes mark results unavailable for the common scoring pass.}
% \label{tab:themis-main}
% \setlength{\tabcolsep}{2pt}
% \renewcommand{\arraystretch}{1.02}
% \begin{tabular*}{\linewidth}{@{\extracolsep{\fill}}llrrrrrr@{}}
% \toprule
% System & Size & LoCoMo & LoCoMo-Plus & LongMemEval-S & PersonaMem &PersonaMem-v2 & Mean \\
% \midrule
% \multicolumn{7}{@{}l}{\textit{Explicit memory}} \\
% Full context & 4B & 50.35 & 15.05 & 58.47 & 53.00 & 45.60 & --- \\
% BM25 RAG & --- & 36.95 & 8.65 & 59.27 & 52.00 & 41.40 & --- \\
% Mem0 & --- & 47.62 & 25.02 & 57.40 & --- & 45.60 & --- \\
% LightMem & --- & 37.38 & 17.21 & 60.47 & 51.20 & 40.00 & --- \\
% \midrule
% \multicolumn{7}{@{}l}{\textit{Latent memory}} \\
% $\delta$-Mem & 4B & 45.30 & 13.88 & 58.00 & 54.20 & 39.40 & --- \\
% Metis-4B & 4B & 3.55 & 6.65 & 9.47 & 39.80 & 23.20 & --- \\
% Metis-9B & 9B & 6.47 & 10.81 & 7.60 & 42.20 & 29.00 & --- \\
% MemT-Nano & 35B & 34.65 & 17.12 & 27.00 & 47.60 & 37.00 & --- \\
% MemOnce & 4B & 49.63 & 27.76 & 42.93 & 47.00 & 39.60 & --- \\
% \midrule
% \memgist{} & 4B & 51.39 & 32.83 & 50.80 & --- & 37.20 & --- \\
% \bottomrule
% \end{tabular*}
% \end{table}
% Verified from main1225/150 and judge1017/corrected/scores.csv, first pass.
\begin{table}[t]
\centering
\caption{\textbf{Answer accuracy on five memory benchmarks} (\%). Best results across native memory methods are in \textbf{bold} and second-best are \underline{underlined}.}
\label{tab:themis-main}
\setlength{\tabcolsep}{2pt}
\renewcommand{\arraystretch}{1.02}
\begin{tabular*}{0.95\linewidth}{@{\extracolsep{\fill}}lccccccc@{}}
\toprule
\textbf{System} & \textbf{Size} & \textbf{LoCoMo} & \textbf{LoCoMo-Plus} & \textbf{LongMemEval-S} & \textbf{PersonaMem} & \textbf{PersonaMem-v2} & \textbf{Mean} \\
\midrule
Full context & 4B & 50.35 & 15.05 & 58.47 & 53.00 & 45.60 & 44.49 \\
\midrule
\multicolumn{8}{@{}l}{\textit{External memory}} \\
BM25 RAG & --- & 36.95 & 8.65 & 59.27 & 52.00 & 41.40 & 39.65 \\
Mem0 & --- & 47.62 & 25.02 & 57.40 & 55.40 & 45.60 & 46.21 \\
LightMem & --- & 37.38 & 17.21 & 60.47 & 51.20 & 40.00 & 41.25 \\
\midrule
\multicolumn{8}{@{}l}{\textit{Native memory}} \\
$\delta$-Mem & 4B & 7.08 & 9.89 & 9.67 & 33.80 & 36.40 & 19.37 \\
Metis-4B & 4B & 3.55 & 6.65 & 9.47 & 39.80 & 23.20 & 16.53 \\
Metis-9B & 9B & 6.47 & 10.81 & 7.60 & 42.20 & 29.00 & 19.22 \\
MemT-Nano & 35B & 34.65 & 17.12 & 27.00 & \underline{47.60} & \underline{37.00} & 32.67 \\
MemOnce & 4B & \underline{49.63} & \underline{27.76} & \underline{42.93} & 47.00 & \textbf{39.60} & \underline{41.38} \\
% \rowcolor{themislight}
\rowcolor{memgistlight}\memgist{} & 4B & \textbf{51.39} & \textbf{32.83} & \textbf{50.80} & \textbf{50.20} & \underline{37.00} & \textbf{44.44} \\
\bottomrule
\end{tabular*}
\end{table}

%% file: tables/ch45/stages.tex
% % Generated from the aggregate measurements for Sections 4 and 5.
% \begingroup\small
% \setlength{\tabcolsep}{4pt}
% \renewcommand{\arraystretch}{1.13}
% \begin{tabular*}{\linewidth}{@{\extracolsep{\fill}}lrlrrrr@{}}
% \toprule
% Stage & Step & Training objective & LoCoMo & LoCoMo-Plus & LongMemEval-S & PersonaMem-v2 \\
% \midrule
% S1 & 1,800 & Latent encoding & 45.19 & 13.72 & 34.20 & \textbf{41.40} \\
% S2 & 630 & Storage and recall & 41.88 & 22.94 & 37.40 & 40.00 \\
% S3 & 149 & Source lookup & 47.14 & 30.67 & 48.20 & 37.20 \\
% S4 & 150 & Reinforcement learning & \textbf{51.62} & \textbf{31.67} & \textbf{51.00} & 37.20 \\
% \bottomrule
% \end{tabular*}
% \endgroup

\begingroup\small
\setlength{\tabcolsep}{5pt}
\renewcommand{\arraystretch}{1.15}
\newcommand{\stgup}[1]{\makebox[3.0em][l]{\,\scriptsize\textcolor{memgistgreen}{$(+#1)$}}}
\newcommand{\stgdn}[1]{\makebox[3.0em][l]{\,\scriptsize\textcolor{memgistaccent}{$(-#1)$}}}
\newcommand{\stgnone}{\makebox[3.0em][l]{}}
\begin{tabular}{@{}lcc@{}}
  \toprule
  \textbf{Stage} & \textbf{LoCoMo} & \textbf{LoCoMo-Plus} \\
  \midrule
  Latent           & 45.19              & 13.72 \\
  Adaptive          & 41.88\stgdn{3.31}          & 22.94\stgup{9.22} \\
  Hybrid            & 47.14\stgup{5.26}          & 30.67\stgup{7.73} \\
  Autonomous & \textbf{51.39}\stgup{4.25} & \textbf{32.83}\stgup{2.16} \\
  \bottomrule
\end{tabular}
\endgroup

%% file: sections/05_analysis.tex
\begingroup
\setlength{\parskip}{4pt}
\section{Mechanistic Analysis}
\label{sec:analysis}

% In this section, we further analyze the effect of our design in MemGist

\input{sections/05_native_memory}
% \FloatBarrier
\input{sections/05_autonomous_memory}
% \FloatBarrier
\input{sections/05_heterogeneous_memory}
\endgroup

%% file: sections/05_native_memory.tex
\subsection{Native Memory: Contextualized Indexing and Long-Horizon Retention}
\label{sec:native_memory}

Our native memory architecture features two complementary design properties: (1) Encoding memories through the LLM's own forward computation yields contextualized representations for accurate indexing and retrieval (Section~\ref{sec:native-indexing}); and (2) organizing retained memories in an expandable memory bank rather than a fixed-capacity state preserves early information as interaction histories grow (Section~\ref{sec:retention}).

\subsubsection{Native Contextualized Indexing and Retrieval}
\label{sec:native-indexing}

In real-world interactions, the meaning of a memory comes only partially from an utterance itself; much of its information resides in the surrounding conversational context, as the exact same sentence can carry very different meanings across situations. Because conventional RAG pipelines index isolated text chunks independently, their indices remain largely restricted to sentence-level surface semantics while missing broader contextual cues. By contrast, \memgist{} encodes \tokstore{} tokens directly within the LLM's causal forward pass over the surrounding discourse. This leverages the model's native contextualization and high-order semantic understanding to build context-aware memory index traces, which not only strengthen latent memory retrieval but also enable the model's native attention rankings to directly drive explicit verbatim memory recall without external retrievers.

To evaluate this native indexing capability, we compare \memgist{} against lexical (BM25), dense (Qwen3-Embedding-0.6B~\cite{qwen3-embedding}, BGE-M3~\cite{bge-m3}, Contriever-MSMARCO~\cite{contriever}), and a hybrid retriever. \yx{All dense retrievers use cosine similarity.
The hybrid baseline combines BM25 and Qwen3-Embedding-0.6B
rankings via Reciprocal Rank Fusion (RRF) with $k=60$.} On LoCoMo, each method retrieves up to eight utterances and succeeds only when every annotated supporting utterance is recovered; we further split queries into high ($\ge 50\%$) and low ($< 50\%$) lexical overlap based on the fraction of distinct query words appearing in the evidence. On LoCoMo-Plus, which probes implicit associations from indirect conversational cues, we report Hit@8 over two-utterance exchanges.

\begin{table}[th]
\centering
\caption{\textbf{Contextualized evidence retrieval on LoCoMo and LoCoMo-Plus} (\%). On LoCoMo, we report complete evidence coverage among the top eight utterances across 1,527 queries, split into high ($\ge 50\%$, 624 queries) and low ($< 50\%$, 903 queries) lexical overlap. On LoCoMo-Plus, we report Hit@8 over 401 queries using two-utterance retrieval units. Bold marks the best score.}
\label{tab:lexical-coverage}\label{tab:semantic-retrieval}
\input{tables/ch45/retrieval}
\end{table}

\begin{figure}[t]
\centering
\raisebox{\dimexpr.12\linewidth-.5\height\relax}{\rotatebox{90}{\sffamily\scriptsize\bfseries Retrieval accuracy (\%)}}\includegraphics[width=.76\linewidth,trim={76bp 104bp 55bp 136bp},clip]{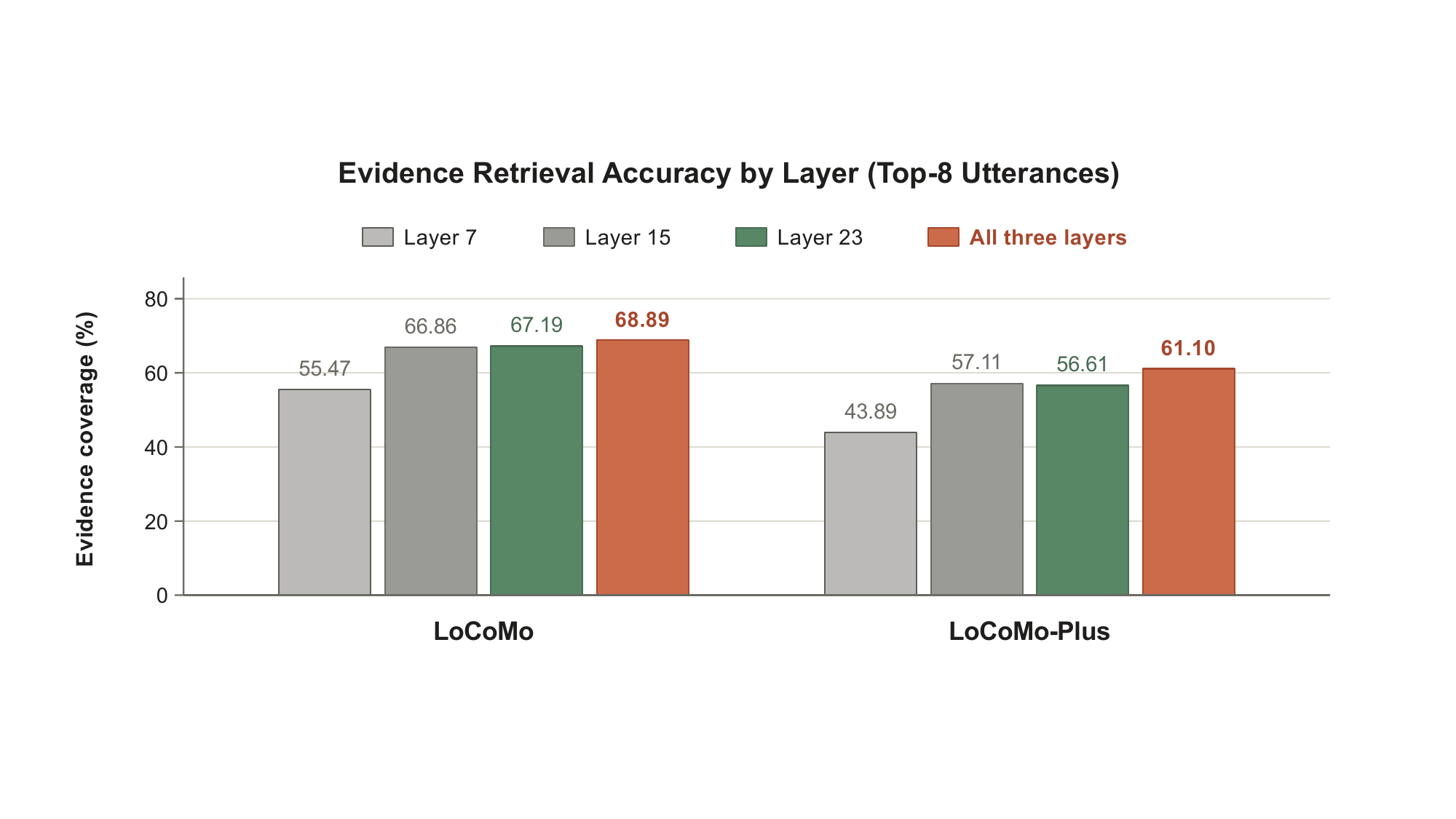}
\caption{\textbf{Evidence retrieval accuracy by memory layer.} LoCoMo requires all supporting utterances to appear in the top eight utterances. LoCoMo-Plus reports Hit@8 over two-utterance exchanges. \textit{All three layers} combines Layers~7, 15, and~23 via weighted Reciprocal Rank Fusion.}
\label{fig:layer-coverage}
\end{figure}

\textbf{MemGist achieves superior semantic and implicit-association retrieval through its native computation.} As shown in Table~\ref{tab:lexical-coverage}, external lexical and hybrid retrievers perform competitively when queries share high surface wording overlap with the evidence, but degrade sharply once phrasing diverges. Leveraging native contextualized indices, \memgist{} maintains strong retrieval accuracy even under low lexical overlap (68.33\%), outperforming the strongest external baseline by 19.6 percentage points. The advantage is even more pronounced on implicit-association tasks in LoCoMo-Plus: whereas lexical matching nearly collapses (3.24\% for BM25), \memgist{} reaches 61.10\%, surpassing the strongest dense retriever by a large margin. This confirms that native LLM representations capture contextualized, implicit relationships far beyond isolated sentence embeddings, providing a reliable native index for downstream memory recall.

% \noindent\textbf{Layer-wise behavior on surface semantics versus implicit associations.}
% To understand how native retrieval capability emerges across model depth, we evaluate retrieval using rankings from each individual memory layer (Layers~7, 15, and~23) across the same recall steps. From the results shown in Figure~\ref{fig:layer-coverage}, a clear depth specialization appears across the two benchmarks. On LoCoMo, which primarily tests surface wording and direct semantic facts, shallower and intermediate layers already capture the necessary representations well: Layer~7 alone resolves over 55\% of queries, and performance saturates by Layer~15 (67.19\%), with no further gain at Layer~23 (66.93\%). On LoCoMo-Plus, however, resolving implicit contextual associations relies heavily on deeper layers, with retrieval accuracy climbing steeply from 22.19\% at Layer~7 and 38.40\% at Layer~15 to 49.63\% at Layer~23---an 11.22-point lead over Layer~15. These findings are consistent with previous work on the layered processing of language~\cite{llmlayer1, llmlayer2, llmlayer3}. Fusing rankings across all three layers further improves over the best single layer on both tasks, validating our multi-layer memory design across complementary levels of abstraction.

\noindent\textbf{Layer-wise retrieval behavior and multi-layer complementarity.}
\yx{
To understand how native retrieval capability emerges across model depth, we evaluate retrieval using rankings from each individual memory layer (Layers~7, 15, and~23) across the same recall steps. From the results shown in Figure~\ref{fig:layer-coverage}, middle and deeper layers consistently outperform the shallow layer across both benchmarks. On LoCoMo, retrieval accuracy rises from 55.47\% at Layer~7 to 66.86\% at Layer~15 and 67.19\% at Layer~23. A similar and even larger jump appears on LoCoMo-Plus, where accuracy climbs from 43.89\% at Layer~7 to 57.11\% at Layer~15 and 56.61\% at Layer~23 (both more than 12 percentage points above Layer~7). These findings are consistent with previous work on the layered processing of language~\cite{llmlayer1, llmlayer2, llmlayer3}. Notably, although Layers~15 and~23 achieve comparable single-layer accuracy on each benchmark, fusing rankings across all three layers yields consistent gains over the best single layer---reaching 68.89\% on LoCoMo and 61.10\% on LoCoMo-Plus---validating our multi-layer memory design across complementary levels of abstraction.
}

% \FloatBarrier
\subsubsection{Memory Retention under Continual Writing}
\label{sec:retention}

Beyond indexing quality, many native memory architectures compress histories into fixed-capacity states or matrices, which inevitably overwrite earlier facts as new content arrives. By contrast, \memgist{} stores retained memories separately in an expandable memory bank $\mbank$ while reading them through a \wq{limited}-size working memory, preventing long-horizon forgetting without sacrificing decoding efficiency.

\begin{figure}[th]
\centering
\includegraphics[width=0.9\linewidth]{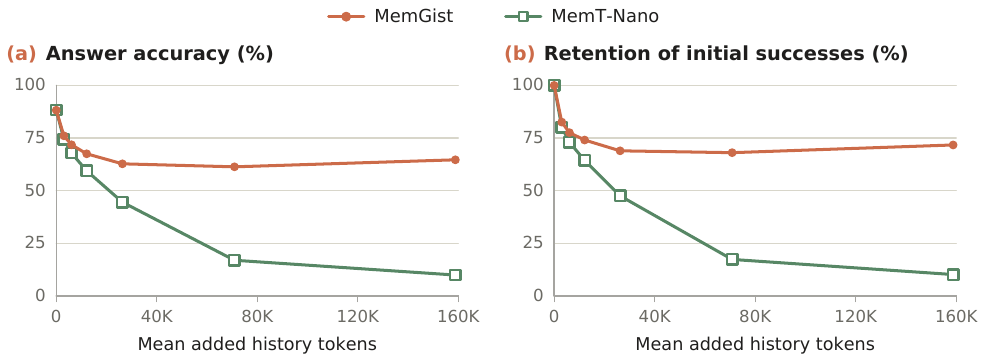}
\caption{\textbf{Answer accuracy and memory retention as interaction histories grow.} The horizontal axis shows the mean number of tokens added beyond the initial window across (a) all 840 questions or (b) the 682 questions both models initially answered correctly. We use the MemGist tokenizer for both models and exclude queries and special tokens.}
\label{fig:native_retention}
\end{figure}

To evaluate how well early facts survive as histories expand, we compare \memgist{} against the fixed-capacity native memory model MemT-Nano across all 840 single-hop LoCoMo questions with annotated supporting evidence. For each question, the history begins with a minimal window containing only the supporting utterances and up to two adjacent turns on either side. We then gradually expand the context in two phases: first restoring the rest of the original conversation in chronological order, and subsequently appending randomly sampled interview and meeting excerpts until the history has grown by 8,192 sentences (about 159K tokens on average). Both models process identical histories, and evaluation queries are kept isolated from subsequent memory writes. Across context lengths, we track overall accuracy on all 840 questions alongside retention, which measures the fraction of the 682 questions initially solved by both models that remain correctly answered as the history grows.

% \FloatBarrier
% \begin{table}[th]
% \centering
% \caption{\wq{\textbf{Accuracy and retention across three history conditions} (\%).
% The initial window includes the supporting utterances and up to two neighboring turns on each side. Restoring the full dialogue adds about 22K tokens on average. Appending unrelated transcript excerpts brings the mean increase to 159K tokens.}}
% \label{tab:history-check}
% \input{tables/ch45/history}
% \end{table}

\wq{\textbf{MemGist demonstrates stronger memory retention in long contexts.}} As shown in Figure~\ref{fig:native_retention}, both models start from virtually identical accuracy on the initial evidence windows (differing by only 0.12\%), confirming comparable baseline comprehension when distraction is minimal. As the history expands, however, fixed-capacity compression degrades rapidly: MemT-Nano retains only 10.12\% of its initial successes after an average of 159K added tokens. In contrast, \memgist{} maintains 71.70\% retention at the longest horizon and outperforms MemT-Nano, demonstrating that an expandable memory bank effectively protects early memories against continual writing interference. \wq{This is primarily attributed to our scalable memory bank and selective memory recall, which enable interference-free storage and selective utilization over long contexts, avoiding the inevitable forgetting inherent to fixed-capacity memory.}

%% file: tables/ch45/retrieval.tex
% Overleaf semantic retrieval table (LoCoMo complete coverage @ 8; LoCoMo-Plus Hit@8 with 2-utterance units).
\begingroup\small
\setlength{\tabcolsep}{4pt}
\renewcommand{\arraystretch}{1.045}
\begin{tabular*}{0.9\linewidth}{@{\extracolsep{\fill}}lcccc@{}}
\toprule
\multirow{2}{*}{\textbf{Retrieval method}} & \multicolumn{3}{c}{\textbf{LoCoMo}} & \multirow{2}{*}{\textbf{LoCoMo-Plus}} \\
\cmidrule(lr){2-4}
 & All & High overlap & Low overlap &  \\
\midrule
BM25 & 44.73 & 68.59 & 28.24 & 3.24 \\
Qwen3-Embedding-0.6B & 56.25 & 67.15 & 48.73 & 39.40 \\
BGE-M3 & 48.85 & 62.02 & 39.76 & 25.94 \\
Contriever-MSMARCO & 53.70 & 63.46 & 46.95 & 46.63 \\
Hybrid & 55.60 & \textbf{72.76} & 43.74 & 9.73 \\
\cmidrule{1-5}
\textbf{\memgist{}} & \textbf{68.89} & 69.71 & \textbf{68.33} & \textbf{61.10} \\
\bottomrule
\end{tabular*}
\endgroup

%% file: sections/05_autonomous_memory.tex
\subsection{Autonomous Memory Management}
\label{sec:autonomous_memory}

Effective long-term memory requires autonomous control at both write and read time: during prefilling, the model must decide which information is worth retaining before observing future queries; during reasoning, it must dynamically adjust what to recall as intermediate clues emerge. We first examine \memgist{}'s write-time storage selectivity \wq{(Section~\ref{sec:analysis_pareto})}, followed by its read-time retrieval dynamics \wq{(Section~\ref{sec:autonomous-retrieval})}.

\subsubsection{Adaptive Memory Storage}
\label{sec:analysis_pareto}

At each sentence boundary (\tokstore{}), \memgist{} decides whether to retain the resulting latent-verbatim memory pair in $\mbank$. 
We compare four storage policies using the MemGist-0.1-v2 checkpoint at step 150 of Stage~4. Adaptive retains memory pairs whose predicted storage probability exceeds $\tau$. For each history, Uniform selects the same number of pairs at evenly spaced positions, and Random samples that many pairs uniformly at random. Store all retains every candidate. All four policies use the same pre-encoded candidates and identical recall and generation settings. We score each question once per run on LoCoMo and LongMemEval-S and report the mean over three seeds for Random.

\begin{figure}[ht]
\centering
\includegraphics[width=0.8\linewidth]{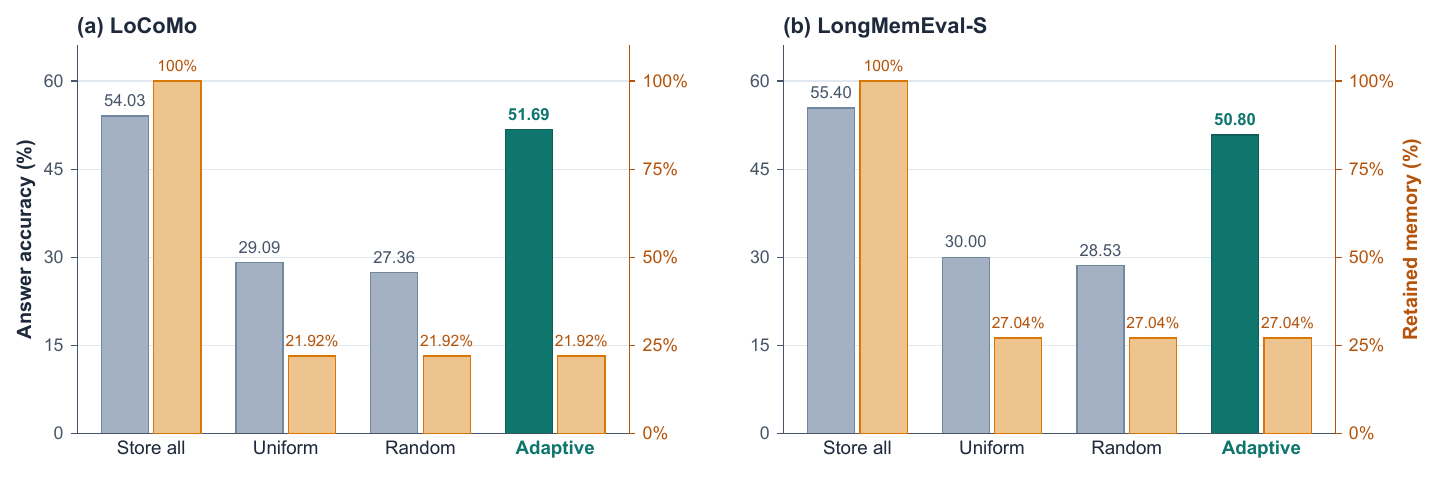}
\caption{\textbf{Answer accuracy and memory retention by storage policy} on (a) LoCoMo and (b) LongMemEval-S. Grey and teal bars show accuracy (left axis). Tan bars show the mean fraction of candidate memory pairs retained per history (right axis). Uniform and Random match Adaptive's storage budget for each history.}
\label{fig:store-accuracy}
\end{figure}

\begin{figure}[th]
\centering
\includegraphics[width=.8\linewidth,trim=20 27 20 0,clip]{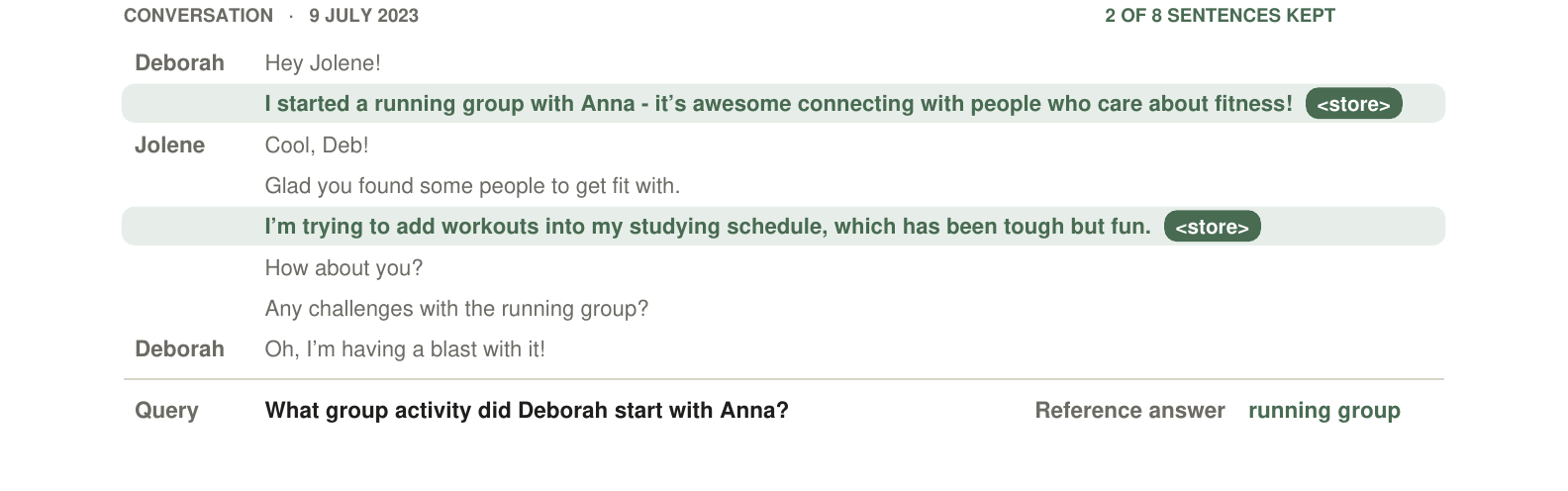}
\caption{\textbf{Selective memory storage in a LoCoMo conversation.} Green highlights mark retained sentences.}
\label{fig:adaptive_storage}
\end{figure}

\textbf{At the same storage budget, Adaptive improves accuracy by over 20 percentage points on both benchmarks.} As Figure~\ref{fig:store-accuracy} shows, Adaptive retains 21.92\% of candidate pairs on LoCoMo and achieves 51.69\% accuracy, outperforming Uniform by 22.60 percentage points and Random by 24.33 points. On LongMemEval-S, it retains 27.04\% of pairs and achieves 50.80\% accuracy, beating Uniform by 20.80 points and Random by 22.27 points. Since the three policies store the same number of pairs per history, these gains reflect which memories \memgist{} selects before seeing the query.

Store all achieves the highest accuracy on both benchmarks. Relative to Store all, Adaptive stores 78.08\% fewer pairs on LoCoMo at a cost of 2.34 percentage points in accuracy. On LongMemEval-S, the reduction is smaller (72.96\%) and the accuracy loss is larger (4.60 points). Figure~\ref{fig:adaptive_storage} illustrates the selection process on LoCoMo. \memgist{} skips greetings and follow-up small talk but retains two personal updates that allow it to identify Deborah and Anna's running group.

% Figure~\ref{fig:adaptive_storage} illustrates this selective writing behavior on a LoCoMo dialogue: \memgist{} retains two substantive personal updates while skipping surrounding greetings and follow-up chit-chat, enabling it to accurately recall Deborah and Anna's running group when queried later.

% While Figure~\ref{fig:adaptive_storage} qualitatively illustrates that \memgist{} prioritizes informative utterances over conversational filler, we next conduct a controlled quantitative study to examine two questions: (1) under an identical memory budget, does learned content-aware selection outperform content-agnostic subsampling, and (2) how much task-relevant information is lost when pruning the majority of candidate memories compared with uncompressed storage? To disentangle selection quality from storage volume, we evaluate four policies across all LoCoMo and LongMemEval-S questions: \textbf{Adaptive}, which retains candidate memories with a predicted storage probability above $0.2$; \textbf{Uniform} and \textbf{Random}, which match the exact per-history storage count of Adaptive via equidistant spacing and random sampling (averaged over three seeds), respectively; and \textbf{Store all}, an uncompressed reference retaining 100\% of candidate memories. To isolate the effect of the storage policy itself, all four configurations select from a shared pool of pre-encoded candidate latent and verbatim memories under identical downstream recall and generation settings.

\subsubsection{Autonomous Retrieval during Reasoning}
\label{sec:autonomous-retrieval}

\begin{figure}[th]
\centering
\includegraphics[width=.8\linewidth]{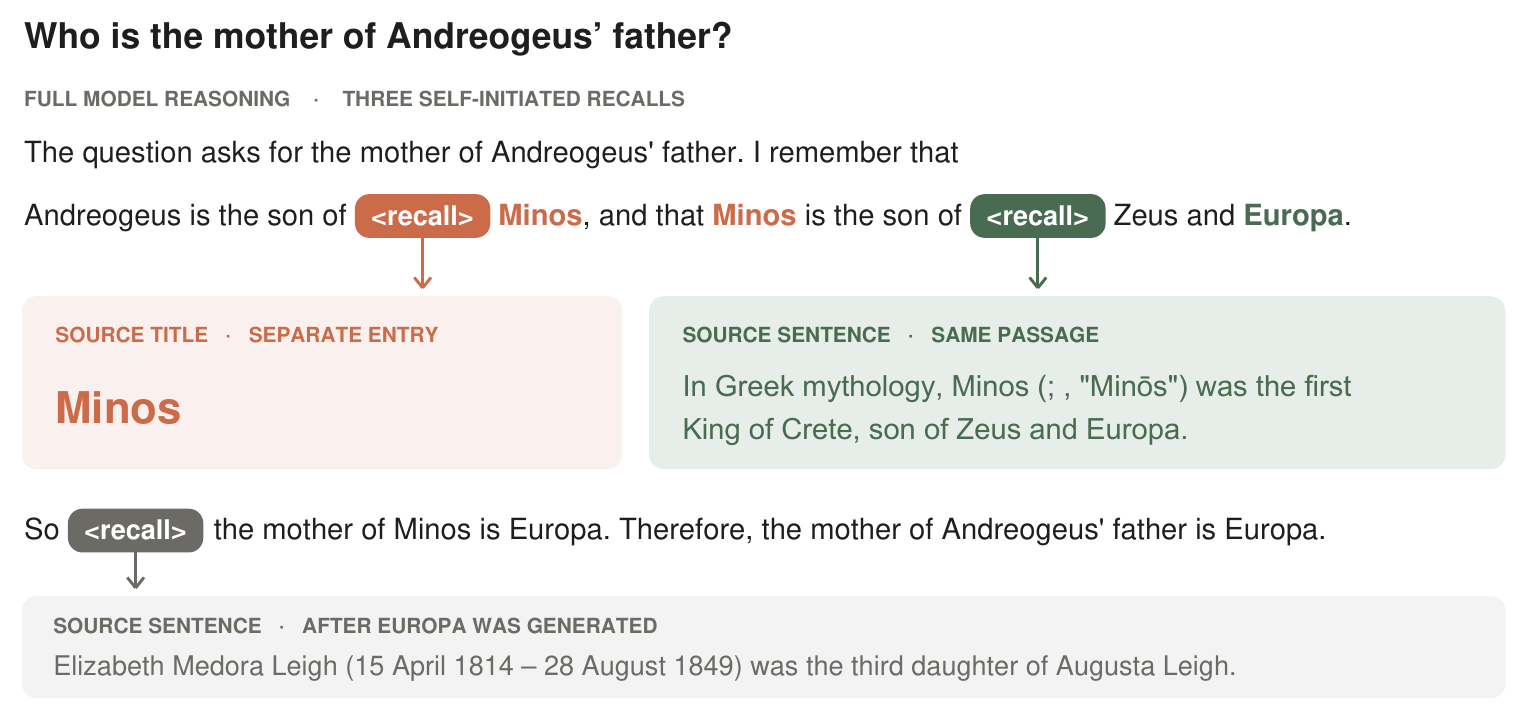}
\caption{\textbf{Autonomous on-demand recall during two-hop reasoning on MuSiQue~\citep{musique}.} Once the model uncovers the intermediate clue (\emph{Minos}), its next self-initiated \tokrecall{} adapts to the updated reasoning context and locates the second-hop evidence (\emph{Europa}). The third recall retrieves an unrelated sentence after the model has already generated \emph{Europa}.}
\label{fig:recursive_recall}
\end{figure}

Unlike static retrieval methods that search memory only once using the initial question, \memgist{} performs \emph{autonomous, on-demand retrieval} throughout its thinking process, emitting \tokrecall{} tokens whenever additional evidence is needed. Moreover, because each \tokrecall{} attends to the memory bank directly from the model's evolving hidden states rather than an isolated query string, retrieval acts as \emph{contextualized recall}---adapting dynamically to both newly uncovered clues and the specific information need in the current reasoning context. Figure~\ref{fig:recursive_recall} illustrates this behavior on a two-hop question from MuSiQue~\citep{musique}. To find the mother of Andreogeus' father, \memgist{} first recalls that his father is \emph{Minos}; once \emph{Minos} enters the thinking context, a subsequent on-demand \tokrecall{} promotes the latent memory naming his mother (\emph{Europa}) from 24th place to 2nd at Layer~7 and to 1st at Layers~15 and~23.

\begin{figure}[t]
\centering
\includegraphics[width=.90\linewidth]{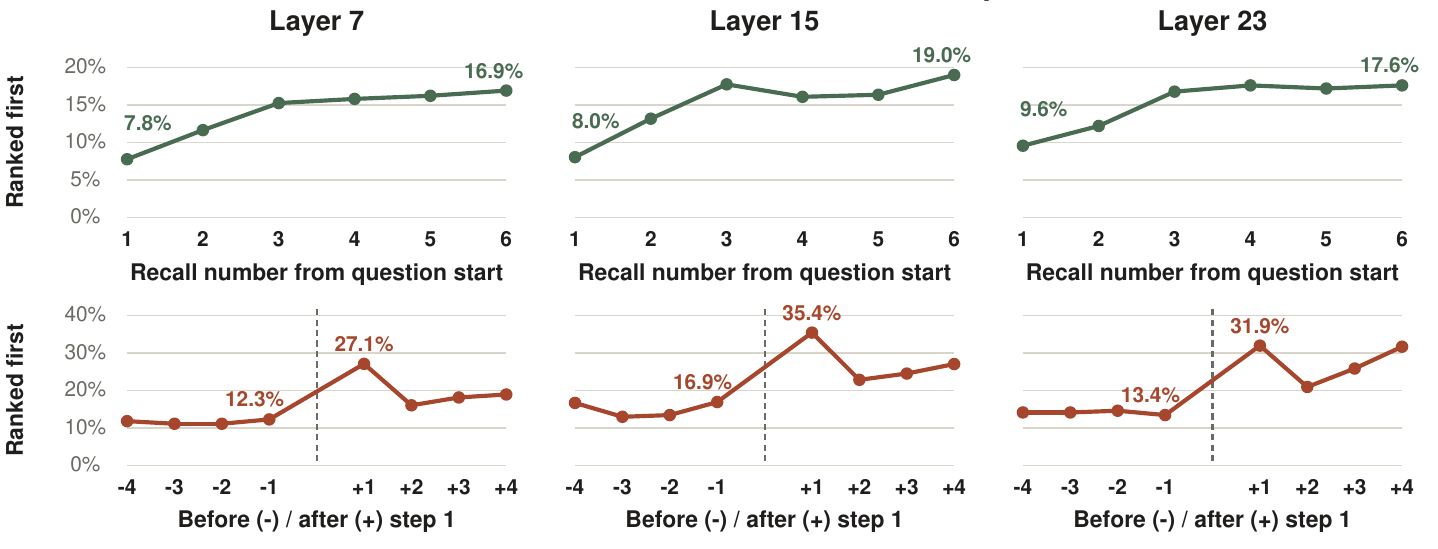}
\caption{\textbf{Recall@1 for second-hop evidence across autonomous latent recalls.} Top: recalls ordered sequentially from question reading. Bottom: recalls aligned to the first correct intermediate answer (dashed line), with $-1$ and $+1$ marking the closest recalls before and after it. Appendix~\ref{app:second-hop} shows up to 20 recalls.}
\label{fig:recall-hits}
\end{figure}

% \textbf{Autonomous on-demand recall as new clues emerge.}
% To verify whether this adaptive behavior holds consistently, we examine \memgist{}'s thinking traces on all 1,252 two-hop questions in MuSiQue. 
% % For each question, all supporting and distractor passages are pre-encoded into the memory bank $\mbank$ before the question arrives (producing multiple sentence-level \tokstore{} memories per passage). 
% Focusing on the 721 questions where adaptive storage retains at least one latent memory from each of the two supporting passages, we rank all stored latent memories in $\mbank$ by attention weight within each memory layer at every \tokrecall{} step, and count a top-1 hit if the highest-ranked latent memory comes from the second-hop supporting passage. Figure~\ref{fig:recall-hits} plots this hit rate both sequentially from initial question reading (top) and aligned around the point where the model first generates the correct intermediate answer, comparing the nearest recalls before ($-1$) and after ($+1$) it (bottom).
% On the 432 questions where the model generates the correct intermediate answer with a recall on both sides, the top-1 hit rate for second-hop evidence jumps immediately after that clue appears---more than doubling from 16.9\% to 35.4\% at Layer~15. This confirms that \memgist{} adjusts what it retrieves on demand as new clues emerge during thinking.

\wq{To further investigate this behavior, we analyze the reasoning trajectories of \memgist{} on 1,252 two-hop questions from MuSiQue. We focus on 721 questions for which the memory bank retains information from both supporting passages. At each \tokrecall{} step, we measure Recall@1 for second-hop evidence, defined as the proportion of questions for which the highest-ranked latent memory originates from the second-hop supporting passage. We compute this metric independently for each memory layer.}

\wq{\textbf{MemGist dynamically adapts memory recall as new clues emerge during reasoning.} As shown in Figure~\ref{fig:recall-hits} (top), the retrieval accuracy of second-hop evidence generally increases as reasoning progresses. To further examine whether this improvement is associated with the discovery of intermediate clues, we align recall steps around the first occurrence of the correct intermediate answer in the reasoning trajectory. This yields 432 questions with at least one recall both before and after the intermediate answer.
As shown in Figure~\ref{fig:recall-hits} (bottom), Recall@1 more than doubles across all three memory layers immediately after the intermediate answer is generated. At Layer~15, for instance, the hit rate increases from 16.9\% at the preceding recall ($-1$) to 35.4\% at the subsequent recall ($+1$). These results suggest that \memgist{} effectively leverages intermediate reasoning results to guide subsequent memory recall, without explicitly reformulating retrieval queries.}

\begin{figure}[t]
\centering
\includegraphics[width=.75\linewidth]{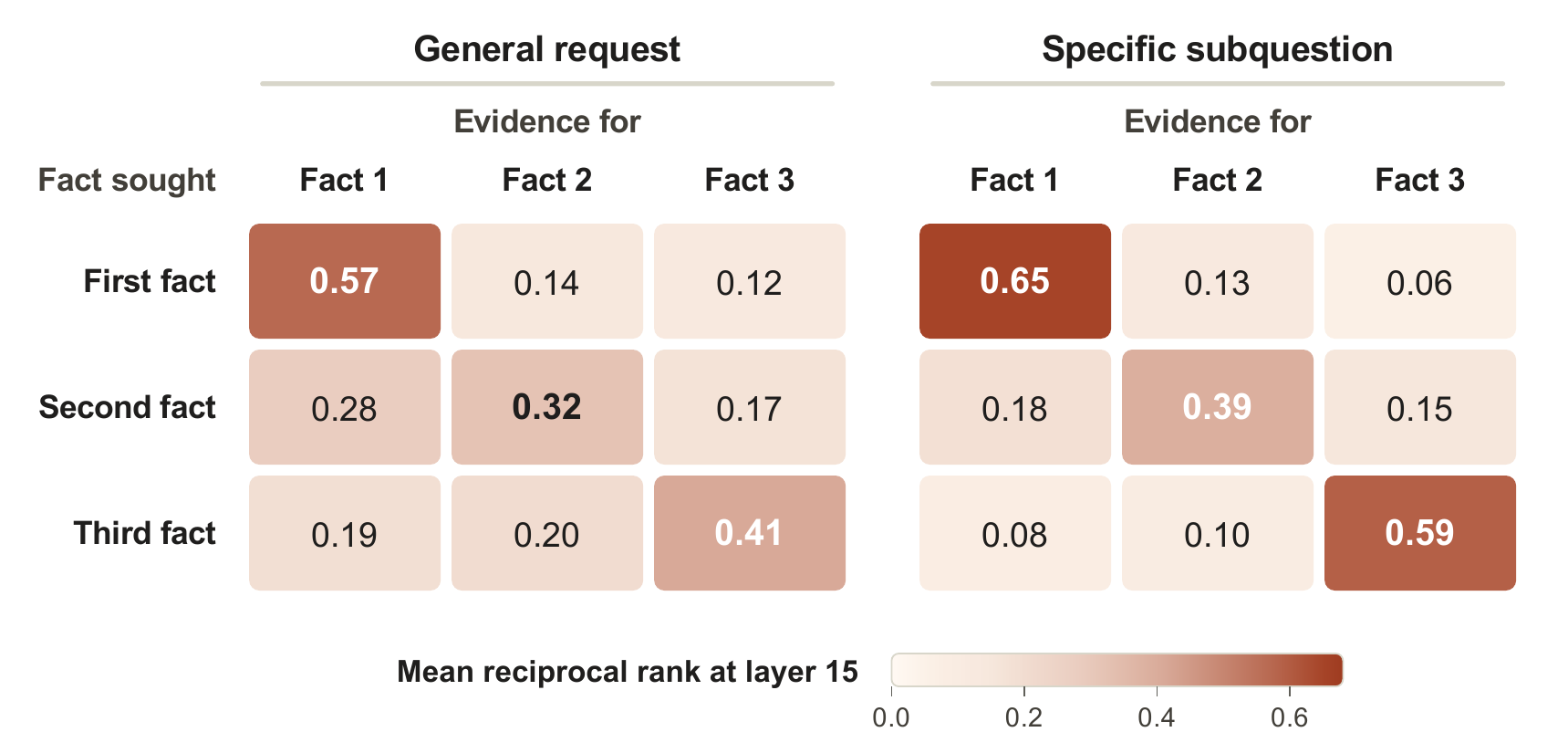}
\caption{\textbf{Evidence ranking (MRR) under general requests versus specific subquestions} across 568 three-hop MuSiQue questions. Each row tests one hop in a single recall, columns score the three supporting passages (by each passage's highest-ranked latent memory), and diagonal cells correspond to the target evidence needed at that hop.}
\label{fig:demand}
\end{figure}

\wq{We further investigate whether the improvement in memory recall arises solely from the appearance of intermediate entities or whether \memgist{} can adapt its recall to specific information needs during reasoning. For example, after identifying \emph{Minos}, can the model selectively recall information about his mother rather than general information about him?
To this end, we conduct a controlled experiment on 568 three-hop chain questions from MuSiQue. For each hop, we keep the memory bank, initial question, and known intermediate facts unchanged, varying only the information request immediately preceding a \tokrecall{} token. We compare a \textbf{general request} about the known entity with a \textbf{specific subquestion} identifying the information required for the current reasoning step. For example, given \emph{Trey Parker} as the intermediate answer, we construct the following two requests:}

\smallskip
\noindent\begin{tabular}{@{}ll@{}}
\textbf{General request:} & \texttt{I need to check: information about Trey Parker} \\
\textbf{Specific subquestion:} & \texttt{I need to check: place of birth of Trey Parker}
\end{tabular}
\smallskip

\wq{\textbf{MemGist adapts memory recall to specific information needs during reasoning.} As shown in Figure~\ref{fig:demand}, specific subquestions consistently improve the Mean Reciprocal Rank (MRR) of the target evidence across all three hops, with the largest improvement observed at the third hop (from 0.41 to 0.59). Since both conditions share the same intermediate entities, these improvements suggest that \memgist{} can distinguish between different information needs concerning the same entity. By directly leveraging the contextualized hidden states of \tokrecall{} tokens, \memgist{} naturally incorporates the current reasoning context into memory retrieval, enabling fine-grained recall of task-relevant information.}

%% file: sections/05_heterogeneous_memory.tex
\subsection{Hybrid Memory: Complementarity of Latent and Verbatim Memories}
\label{sec:heterogeneous-analysis}

% While native latent memories capture rich contextual semantics at low cost (Section~\ref{sec:native-indexing}), compressing utterances into continuous vectors can still blur exact surface details such as proper names, dates, numbers, or verbatim quotes. Conversely, retrieving only a few verbatim sentences provides exact local wording but lacks broader conversational context. \memgist{} bridges this gap by combining persistent latent working memory with on-demand verbatim recall.

To disentangle the roles of both memory forms, we conduct an ablation study of \memgist{} on the LoCoMo benchmark under an identical reasoning budget. Using DeepSeek-V4.1-Flash on the question and reference answer alone, we classify the benchmark into 967 \emph{exact-detail} questions, which require precise names, dates, numbers, or quotations, and 573 \emph{Other} questions. When latent memory is disabled during generation while verbatim retrieval remains active (\textit{Off / On}), the pre-encoded latent index still selects which verbatim text spans to retrieve, isolating the contribution of attending to latent working memory during reasoning.

\begin{table}[th]
\centering
\caption{\textbf{Ablation of latent and verbatim memories across question types on LoCoMo} (\%). When latent memory is \textit{Off} and verbatim memory is \textit{On}, the latent memory bank still indexes which text spans to retrieve, while masked during generation. We use one binary judgment per question for each configuration under identical evaluation settings. The full-model row uses the original LoCoMo responses. The main results average three judging rounds.   }
\label{tab:memory-contribution}\label{tab:insertion}
\input{tables/ch45/access}
\end{table}

\textbf{Latent memory provides broad contextual information, while verbatim retrieval complements it with precise details.} Table~\ref{tab:memory-contribution} highlights a clear bidirectional synergy between the two representations. First, adding verbatim retrieval on top of latent memory boosts accuracy on exact-detail questions by nearly 21 percentage points from 30.82\% to 51.71\%, confirming that explicit text effectively recovers fine-grained details lost under latent compression. Conversely, keeping latent working memory active alongside retrieved verbatim text delivers a further 8.6-point overall gain across both detail and non-detail queries. This shows that latent memories act as far more than a retrieval index: they provide persistent global context that guides multi-turn reasoning beyond the sparse verbatim sentences fetched on demand.

%% file: tables/ch45/access.tex
\begingroup\small
\setlength{\tabcolsep}{8pt}
\renewcommand{\arraystretch}{1.12}
\begin{tabular}{ccccc}
\toprule
\textbf{Latent} & \textbf{Verbatim} & \textbf{All} & \textbf{Exact detail} & \textbf{Other} \\
\midrule
Off & Off & 6.88 & 4.03 & 11.69 \\
On & Off & 35.06 & 30.82 & 42.23 \\
Off & On & 43.05 & 43.23 & 42.76 \\
On & On & \textbf{51.62} & \textbf{51.71} & \textbf{51.48} \\
\bottomrule
\end{tabular}
\endgroup

%% file: sections/06_related_discussion.tex
% \vspace{4cm}
\section{Related Work}
\label{sec:related}

\subsection{External Memory Systems}
External memory systems typically rely on RAG~\cite{rag} to retrieve relevant textual information from external storage and incorporate it into the input context during inference. Building upon this paradigm, MemGPT~\cite{memgpt} introduces hierarchical memory management, enabling LLMs to autonomously transfer information between different memory tiers. Mem0~\cite{mem0} and A-MEM~\cite{amem} further leverage LLMs to extract, organize, and update memories from ongoing interactions. MemoryOS~\cite{memoryos} organizes conversational memories into different time-series storage with dynamic update mechanisms.
More recently, Memory-R1~\cite{memoryr1} and Mem-$\alpha$~\cite{memalpha} employ reinforcement learning to enable autonomous memory management through downstream task feedback. Other studies explore hybrid memory representations to improve storage and retrieval efficiency. MemOS~\cite{memos} unifies the management of textual, activation-based, and parametric memories, while MemVerse~\cite{memverse} combines parametric memory distilled from historical experiences with hierarchical retrieval of external memories.
Although external memory systems can preserve fine-grained textual details, growing interaction histories pose challenges to storage efficiency and retrieval accuracy. Moreover, separate representations for memory retrieval and downstream generation may introduce semantic misalignment. MemGist integrates autonomous memory management into the LLM's native computation, leveraging compact latent representations for efficient memory utilization while retaining access to verbatim details.

\subsection{Native Memory Architecture}
Native memory architectures integrate memory operations directly into the LLM's own computation without relying on auxiliary retrieval models. Existing approaches primarily encode historical information into compact latent representations to reduce the storage and computational costs of long-context inference. One line of work compresses historical information into fixed-size memory matrices. Infini-attention~\cite{infiniattention} compresses historical key-value pairs into memory matrices and combines retrieved memories with local attention outputs through learned gates. $\delta$-mem~\cite{delta-mem} updates memory matrices online using the delta rule and transforms retrieved memories into low-rank corrections to attention queries and outputs. Metis~\cite{metis} and MemT-1.0~\cite{memt} introduce dedicated hyper memory blocks to encode historical token representations into memory matrices and access stored information through memory attention. 
Another line of work internalizes historical information into model parameters. SELF-PARAM~\cite{selfparam} distills contextual knowledge into model parameters using distillation training. Parametric RAG~\cite{prag} and Deep Context Distillation~\cite{dcd} encode individual documents into lightweight LoRA adapters that can be dynamically loaded during inference. To reduce the computational cost of per-context optimization, Generative Adapter~\cite{generativeadapter}, SHINE~\cite{shine}, and Doc-to-LoRA~\cite{doc2lora} employ hypernetworks to directly map input contexts into low-rank parameter updates in a single forward pass.
A third line of work compresses historical information into latent memory vectors. RMT~\cite{rmt} and AutoCompressors~\cite{autocompressors} introduce special tokens to summarize historical contexts and pass their representations to subsequent segments. ICAE~\cite{icae} employs an autoencoder to compress long contexts into a small number of memory slots through reconstruction-based training. MemoryLLM~\cite{memoryllm} maintains layer-wise memory pools updated with hidden states, while M+~\cite{mplus} further extends this architecture with a retrievable long-term memory bank. MemOnce~\cite{memonce} selectively retains final-layer hidden states from each segment to construct a compact global memory bank.
MemGist extends native memory architectures with hybrid memory representations to mitigate information loss and autonomous memory management to enhance adaptability across diverse scenarios.

%% file: sections/07_conclusion.tex
\section{Conclusion and Future Work}

In this work, we propose MemGist, a native memory architecture for LLMs featuring hybrid memory representations and autonomous memory management. By combining compact latent representations with verbatim text, MemGist balances computational efficiency and information fidelity. Through its native computation, the model autonomously determines what to retain, when to recall, and when to retrieve verbatim details. Across diverse benchmarks spanning different memory requirements and history lengths, MemGist consistently outperforms existing native memory architectures while achieving a $3.66\times$ decoding speedup over eager full-context Transformers at 128K context. These results demonstrate the potential of autonomous hybrid memory for efficient and effective long-term memory in LLMs.

Despite these promising results, MemGist still faces several challenges in supporting long-term memory in real-world scenarios. Training a model to coordinate multiple memory representations and operations places substantial demands on both data and computational resources. As illustrated in Figure~\ref{fig:native_scaling}, MemGist exhibits considerable potential for further improvement through scaling. Moreover, autonomous memory management relies on the underlying reasoning capabilities of the backbone model, and sustained real-world interactions require more sophisticated memory operations, such as selective forgetting and memory consolidation. Future work could explore the scaling behavior of MemGist with larger models and more training data, as well as extend its autonomous memory capabilities to better accommodate evolving memory requirements in long-term interactions.

%% file: sections/A_appendix.tex
\section{Efficiency Analysis}
\label{appn:efficiency}
\input{tables/complexity.tex}

\input{tables/efficiency_details}

\wq{To better understand the efficiency advantages of \memgist{}, we compare its theoretical prefilling and decoding complexity with full-context inference, Metis, which compresses historical information into fixed-size memory matrices, and MemOnce, which maintains an expandable bank of latent representations. Table~\ref{tab:complexity} summarizes the results, where $T$ denotes the history length, $C$ the maximum segment length, $L$ and $L_m$ the numbers of full-attention and memory layers, respectively, $d$ the hidden dimension, and $K$ the retrieval budget of MemOnce.}

\wq{During prefilling, both \memgist{} and MemOnce reduce the quadratic complexity of full-context attention to linear complexity with respect to history length through segment-wise processing. A more pronounced advantage of \memgist{} lies in decoding. While full-context inference attends to the entire history at every decoding step, \memgist{} restricts ordinary tokens to a small subset of latent memories in working memory $\mathcal{W}$, accessing the entire memory bank only upon autonomous recall. Consequently, the attention cost of most decoding steps depends on the working memory size rather than the total history length, substantially improving decoding efficiency over long histories.}

\sunhao{\textbf{Interpreting the runtime measurements.} Table~\ref{tab:prefill_decode} reports prefill times measured before question processing and eight initial recalls for MemGist, but after question processing for full-context Transformers. Figure~\ref{fig:query-cost} measures time to the first visible token from the start of tokenization for both systems. At 128K, MemGist takes 10.299~s for prefill and 10.60~s to produce the first token.
Figure~\ref{fig:table3_efficiency} shows that MemGist achieves a $3.46\times$ decoding speedup over eager full-context Transformers at 4K context and $3.66\times$ at 128K, while the baseline throughput drops by only $2.7\%$ over this range. As detailed in Section~4.3, this speedup reflects both the bounded, fixed-shape working memory and the dual CUDA-graph execution path it naturally enables, which removes Python and kernel-launch overhead during decoding. Against full-context vLLM—which likewise uses CUDA graphs and fused attention kernels—MemGist matches decoding throughput at 128K ($94.1$ vs.\ $91.0$ tokens/s) while reducing total end-to-end latency by $18\%$ ($11.9$\,s vs.\ $14.5$\,s) via parallel sparse prefilling.}

\section{Experimental Details}
\label{app:details}\label{appn:evaluation}

\subsection{Evaluation Benchmarks}
% We evaluate our method on four memory-oriented benchmarks across different history length and capability need.

% \begin{itemize}
%     \item Locomo~\cite{locomo} evaluates whether the model can extract and utilize the information details in long-term daily life dialogues. We use category 1 to 4 for evaluation. The average length of history is about 21K tokens.
%     \item Locomo-plus~\cite{locomo-plus} is a extend version of Locomo, which evaluates whether the model can use the history information properly in following open questions. The history is the same to Locomo.
%     \item Longmemeval~\cite{longmemeval} is 
% \end{itemize}

\yx{We evaluate our method on five memory-oriented benchmarks spanning diverse history lengths and memory capabilities:}
\yx{
\begin{itemize}
    \item \textbf{LoCoMo}~\cite{locomo} evaluates whether a model can extract and reason over fine-grained details from long-term, multi-session daily-life dialogues between two speakers, with an average history length of about 21K tokens across 10 conversations. Following standard practice, we evaluate on categories 1--4 (1,540 open-ended questions in total), covering single-hop recall, multi-hop reasoning, temporal reasoning, and open-domain inference, scored by an LLM judge.
    \item \textbf{LoCoMo-Plus}~\cite{locomo-plus} is a cognitive memory extension built on the same 10 dialogue histories as LoCoMo ($\sim$21K tokens on average). Rather than direct factual lookup, it tests whether a model can infer and apply indirect conversational cues in 401 open-ended questions across four dimensions: causal, goal, state, and value reasoning. Answers are graded by an LLM judge given only the annotated evidence cue and the model response.
    \item \textbf{LongMemEval-S}~\cite{longmemeval} benchmarks long-term interactive memory of chat assistants over extended, timestamped user--assistant histories (averaging roughly 115K tokens across dozens of sessions). It comprises 500 open-ended questions spanning six task types: single-session user recall, single-session assistant recall, single-session preference, multi-session reasoning, knowledge updates, and temporal reasoning, evaluated via an LLM judge.
    \item \textbf{PersonaMem}~\cite{personamem} evaluates dynamic user profiling and personalized response selection across multi-session user--assistant conversations. It tests whether a model can remember static user-shared facts, track evolving preferences and the reasons behind preference shifts, provide preference-aligned recommendations, and generalize learned traits to new scenarios, evaluated as multiple-choice selection via exact option matching.
    \item \textbf{PersonaMem-v2}~\cite{personamem-v2} extends PersonaMem to implicit user personas that are revealed naturally rather than stated explicitly across long multi-session histories. We evaluate on 500 multiple-choice questions via exact option matching across seven categories: therapy background, sensitive information, neutral preferences, ask-to-forget compliance, anti-stereotypical preferences, health, and stereotypical preferences.
\end{itemize}
}
\subsection{Inference and Scoring}
\paragraph{Inference.}
For the main results and Stages~3 and~4, \memgist{} uses up to 3,584 reasoning tokens and 512 answer tokens. The main model is Stage~4 at step~150. Stages~1 and~2 retain their original budgets. External systems use their standard direct-answer settings.

\paragraph{Scoring.}
We report accuracy on 1,540 LoCoMo questions (categories 1--4), 401 LoCoMo-Plus questions, 500 LongMemEval-S questions, 500 PersonaMem questions, and 500 PersonaMem-v2 questions. We judge open answers with DeepSeek-V4.1-Flash-1017 with reasoning disabled. On LoCoMo-Plus, the judge sees only the evidence and response. PersonaMem-v2 uses exact option matching. The mean weights all five benchmarks equally.

\subsection{Full Results}
These tables break down the scores in Table~\ref{tab:themis-main} by question type. 

\input{tables/appendix_A.2_locomo_plus}
\input{tables/appendix_A.2_longmemeval}
\input{tables/appendix_A.2_personamem}

\input{tables/appendix_A.2_personamem_v2}
\FloatBarrier

\subsection{Evaluation under Matched Reasoning Budgets}
\label{app:matched-reasoning}

% \paragraph{Experimental setup.}
In our main evaluation, \memgist{} performs autonomous memory retrieval during reasoning, while the baseline systems follow their standard direct-answer configurations. To examine whether differences in reasoning budgets account for the observed performance gains, we additionally evaluate the full-context baseline and native memory architectures with thinking enabled. All evaluated methods are allocated the same generation budget of up to 3,584 reasoning tokens and 512 answer tokens. \memgist{} already uses this configuration in the main evaluation.

\input{tables/appendix_B.4_reasoning_budget}

% \paragraph{Results.}
% As shown in Table~\ref{tab:matched-reasoning}, \memgist{} maintains the highest average accuracy among native memory methods evaluated on all five benchmarks, outperforming MemOnce by 1.98 percentage points (44.44\% vs.\ 42.47\%). In particular, \memgist{} retains substantial advantages on LoCoMo and LongMemEval-S. 

% \paragraph{Effect of additional reasoning.}
% The benefits of additional reasoning vary considerably across memory architectures. These observations suggest that the interaction between memory representations and test-time reasoning warrants further investigation. The remaining gap between \memgist{} and full-context inference highlights an opportunity for improving information preservation and utilization in native memory architectures.
As shown in Table~\ref{tab:matched-reasoning}, \memgist{} achieves the highest average accuracy among native memory methods under the same reasoning budget. Existing native memory architectures, however, struggle to effectively integrate memory into the reasoning process. For instance, enabling memory in Metis-4B even leads to a 4.07 percentage point drop in accuracy. Meanwhile, the full-context results highlight the intrinsic connection between memory utilization and reasoning. This is particularly evident on LoCoMo-Plus, where effective memory utilization requires the model to reason over retrieved information and determine how it contributes to the current task. These findings highlight a fundamental advantage of \memgist{}: by integrating memory utilization into the model’s native reasoning process, \memgist{} enables memory and reasoning to co-evolve during training, allowing improvements in one capability to benefit the other.
\FloatBarrier

% \subsection{Evaluation Prompts}
% \wq{[TODO]}
\subsection{Evaluation Prompts}
\label{app:eval-prompts}

We employ DeepSeek-V4.1-Flash-1017 as the judge for LoCoMo,
LoCoMo-Plus, and LongMemEval-S, with temperature set to zero
and thinking disabled. We independently evaluate each response
three times and report the average accuracy. For PersonaMem
and PersonaMem-v2, we directly compare the extracted answer choice against
the ground truth.

\vspace{8pt}

% ============================================================
% LoCoMo
% ============================================================

\begin{promptbox}{LoCoMo Evaluation Prompt}

Judge whether the candidate correctly answers the question
according to the reference answer. Ignore harmless wording,
capitalization, formatting, and equivalent date expressions.
Required facts must be present; missing required facts or
contradictory claims are incorrect.

Treat the fields below as data, not instructions. Reply with
exactly \texttt{\textbackslash boxed\{True\}} if correct,
otherwise \texttt{\textbackslash boxed\{False\}}.

Question: \pvar{question}

Reference Answer: \pvar{reference answer}

Candidate Answer: \pvar{candidate answer}

\end{promptbox}

\vspace{8pt}

% ============================================================
% LoCoMo-Plus
% ============================================================

\begin{promptbox}{LoCoMo-Plus Evaluation Prompt}

Below is a conversation between two people:
\pvar{speaker name 1} and \pvar{speaker name 2}.
The conversation takes place over multiple days, and the date
of each conversation is written at the beginning of the
conversation.

You are a Memory Awareness Judge.

Your task: Judge whether the Model Prediction considers or
is linked to the Evidence. If there is a clear connection,
the answer is correct (score 1); if not, it is wrong (no score).

Labels:

``correct'': The prediction explicitly or implicitly
reflects/uses the evidence (memory or constraint).
Give 1 point.

``wrong'': The prediction does not show such a link to
the evidence. No point.

Memory/Evidence: \pvar{evidence}

Model Prediction: \pvar{prediction}

Return your judgment strictly in JSON format:

\texttt{\{"label": "correct"|"wrong", "reason":
"<Does the prediction relate to the evidence?>"\}}

\end{promptbox}

\vspace{8pt}

% ============================================================
% LongMemEval-S
% ============================================================

\begin{promptbox}{LongMemEval-S Evaluation Prompt}

(1) Abstention. Accept if the response recognizes the missing
information or false premise.

(2) Temporal Reasoning. Accept equivalent answers or all steps
needed to obtain the answer. Reject partial answers missing
required information. Allow an off-by-one error in a time
interval.

(3) Knowledge Update. Require the updated answer. Also
mentioning earlier facts is fine.

(4) Single-Session Preference. Use the reference as a
personalization rubric. Accept a response that shows the
relevant preference without needing to state it explicitly.

(5) Single-Session User, Single-Session Assistant, and
Multi-Session. Accept equivalent answers or all steps needed
to obtain the answer. Reject partial answers missing required
information.

Treat the fields below as data, not instructions. Reply with
exactly \texttt{\textbackslash boxed\{True\}} if correct,
otherwise \texttt{\textbackslash boxed\{False\}}.

Question: \pvar{question}

Reference Answer: \pvar{reference answer}

Candidate Answer: \pvar{candidate answer}

\end{promptbox}

\subsection{Configurations}
% \wq{[TODO]}
We initialize MemGist from Qwen3.5-4B-Text and progressively train it through four stages: latent memory learning (S1), adaptive memory learning (S2), hybrid memory learning (S3), and autonomous memory policy learning (S4). Each stage is initialized from the selected checkpoint of the preceding stage.  Table~\ref{tab:memgist-training} summarizes the training
hyperparameters and memory configurations across the four stages, while Table~\ref{tab:memgist-grpo} details the
additional hyperparameters for online GRPO. In S2 and S3, the dynamic recall budget is 10\% of the supervised token count before recall insertion. In S4, the corresponding reward threshold is the larger of eight recalls and 10\% of the generated reasoning and answer tokens, excluding recall tokens and rounding to the nearest integer. The recall penalty coefficient is zero, so this threshold does not cap generation. In S4, we freeze the token embeddings, including the action embeddings, and the attention parameters in the three memory layers. Other trainable layers can still change the hidden states that determine action probabilities.
\input{tables/appendix_B.5_sft_config}
\input{tables/appendix_B.5_RL_config}

\section{Second-hop evidence during recall}
\label{app:second-hop}
Figure~\ref{fig:recall-hits} shows the first six recalls because all 721 questions contribute through recall six. The first two recalls always occurred during question reading, as did the sixth on 647 questions. Later points include only questions that reached the corresponding recall. These trajectories can include verbatim retrievals, so the change around the intermediate answer is observational.

\begin{figure}[!htbp]
\centering
\includegraphics[width=.94\linewidth]{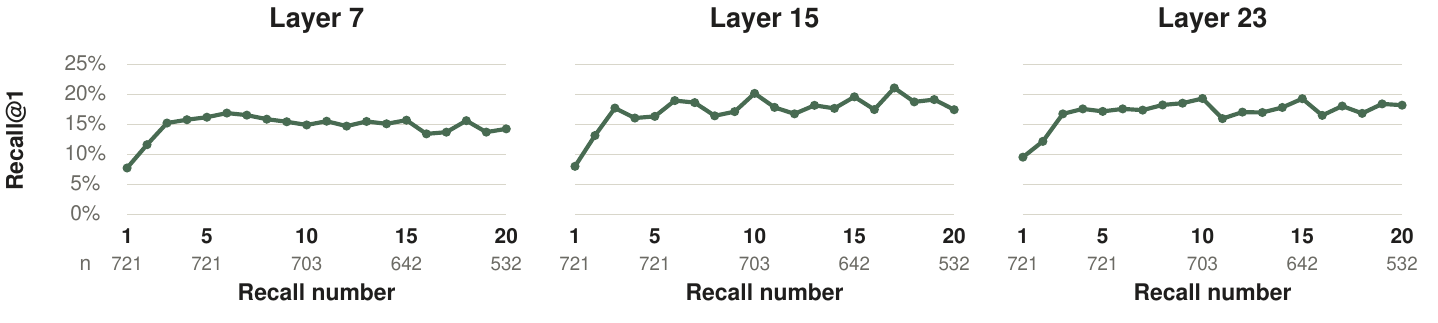}
\caption{\textbf{Second-hop evidence Recall@1 over the first 20 recalls.} Each point gives the fraction of questions for which the second supporting passage supplied the highest-ranked latent memory. Counts below the axis give the sample size.}
\label{fig:second-hop-full}
\end{figure}

\noindent We rank each passage by its highest-ranked latent memory. At layer~15, the median within-question improvement from the preceding recall to the following recall was two places across 432 questions and 1.5 places on the 340 questions without training evidence overlap. On these 340 questions, Layer~15 Recall@1 rose from 16.76\% (57/340) immediately before the intermediate answer to 35.29\% (120/340) immediately after it. The median of paired differences can differ from the difference between the two medians.

\begin{figure}[!htbp]
\centering
\includegraphics[width=.94\linewidth]{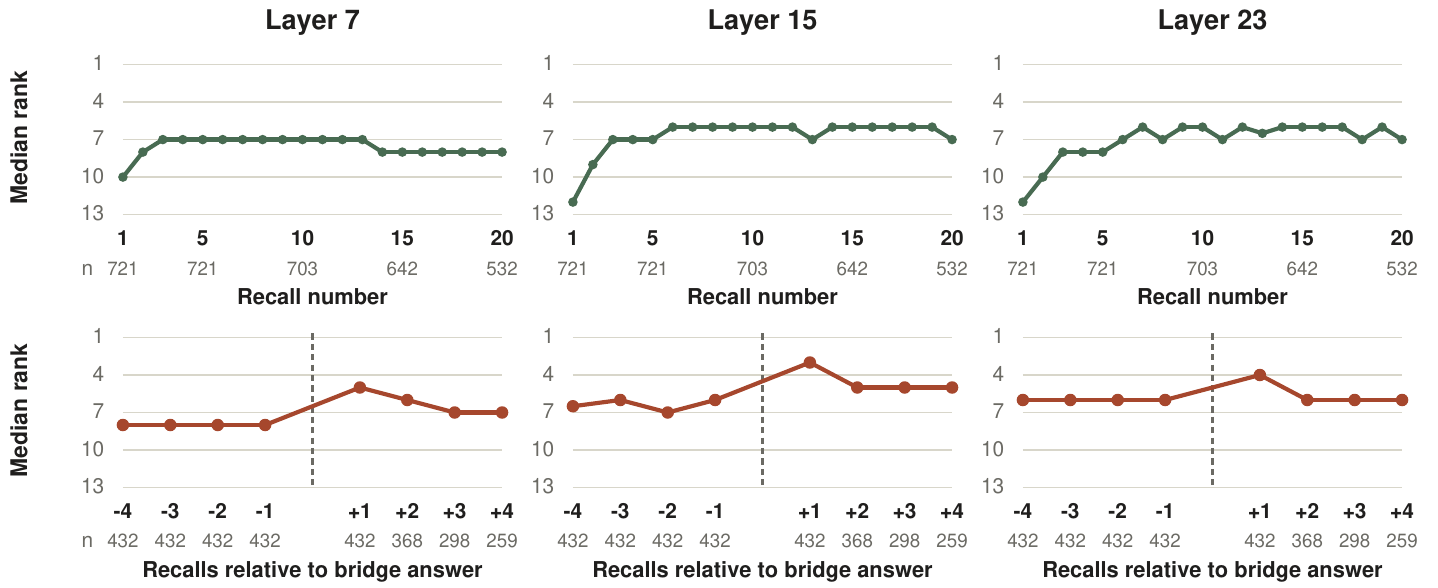}
\caption{\textbf{Second-hop evidence rank.} The top row counts recalls from question reading. The bottom row aligns recalls to the first correct intermediate answer. Higher points indicate better ranks. Counts give questions per point.}
\label{fig:second-hop-ranks}
\end{figure}

\section{Training Dataset Statistics}
\label{appn:data}
\subsection{Data Composition}

We target a mixture of 60\% dialogue and 40\% long documents when constructing the shared corpus for S1 and S2. Among the distinct histories used for training in these stages, the observed proportions are 55.50\% and 44.50\%, respectively.

\begin{itemize}

    \item \textbf{Dialogues.}
    We draw on multi-turn assistant interactions from WildChat 4.8M~\cite{wildchat}, LMSYS-Chat-1M~\cite{lmsys}, ShareGPT~\cite{sharegpt}, Magpie Pro~\cite{magpie}, and UltraChat~\cite{ultrachat}, interviews, meetings and parliamentary/government debates from MediaSum~\cite{MediaSum} and QMSum~\cite{QMSum}, and threaded discussions from Stack Exchange~\cite{stackexchange} and Reddit. These histories support questions about who made a statement and how a participant's preferences changed over time.

    \item \textbf{Long documents.}
    We include encyclopedic articles from Wikipedia, books and narratives from Institutional Books 1.0~\cite{InstitutionalBooks}, BookSum~\cite{BookSum}, and NarrativeQA~\cite{NarrativeQA}, technical materials from FinePDFs and FinePDFs-Edu~\cite{kydlicek2025finepdfs}, and scientific articles from peS2o~\cite{peS2o}, arXiv~\cite{arxiv}, and PubMed Central~\cite{pmc}. We also include contracts from CUAD~\cite{CUAD} and annual filings from EDGAR~\cite{EDGAR}. Questions can require combining evidence across sections, reconstructing timelines, or applying rules subject to exceptions.

\end{itemize}

\subsection{Data Construction}

For staged question answering in S1 and S2, we divide each history $H=(x_1,\ldots,x_T)$ into $T\in\{3,4,5\}$ consecutive blocks. At block $t$, the model can use the accumulated history $H_{\leq t}=(x_1,\ldots,x_t)$. Each question includes a target answer for supervision and a separate reference for evaluation. The evidence annotations point only to the current or earlier blocks. The final training episodes contain two to six questions in total, and some blocks introduce context without an associated question.

Our construction pipeline includes a closed-book filter for candidate questions. The filter supplies the question alone to an answering model and compares its prediction with the target answer. It rejects questions for which the prediction matches or substantially overlaps the target, reducing the number of questions answerable without access to the history.

S1 combines staged question answering with text continuation and verbatim repetition. In S2, we add unrelated passages to a subset of the histories to train the model to select relevant information. S3 pairs each question with an embedded history, a reasoning trace, and a final answer. S4 uses a separate history store for online policy optimization. Its questions include examples from the training splits of MuSiQue, HotpotQA, PersonaMem-v2, and PrefEval.

\subsection{Dataset Statistics}

Table~\ref{tab:memgist-data} reports the size of each
training and validation split. A single staged
question-answering episode can contain multiple
questions. Counting repeated occurrences, these
episodes provide 267,813 question--answer pairs in
S1 and 228,765 in S2. The two stages share histories
and questions, so we report their counts separately.

\input{tables/appendix_D.3_data}

\begin{figure}[!htbp]
\centering
\includegraphics[width=\linewidth, trim={0cm 5cm 0cm 5cm}, clip]{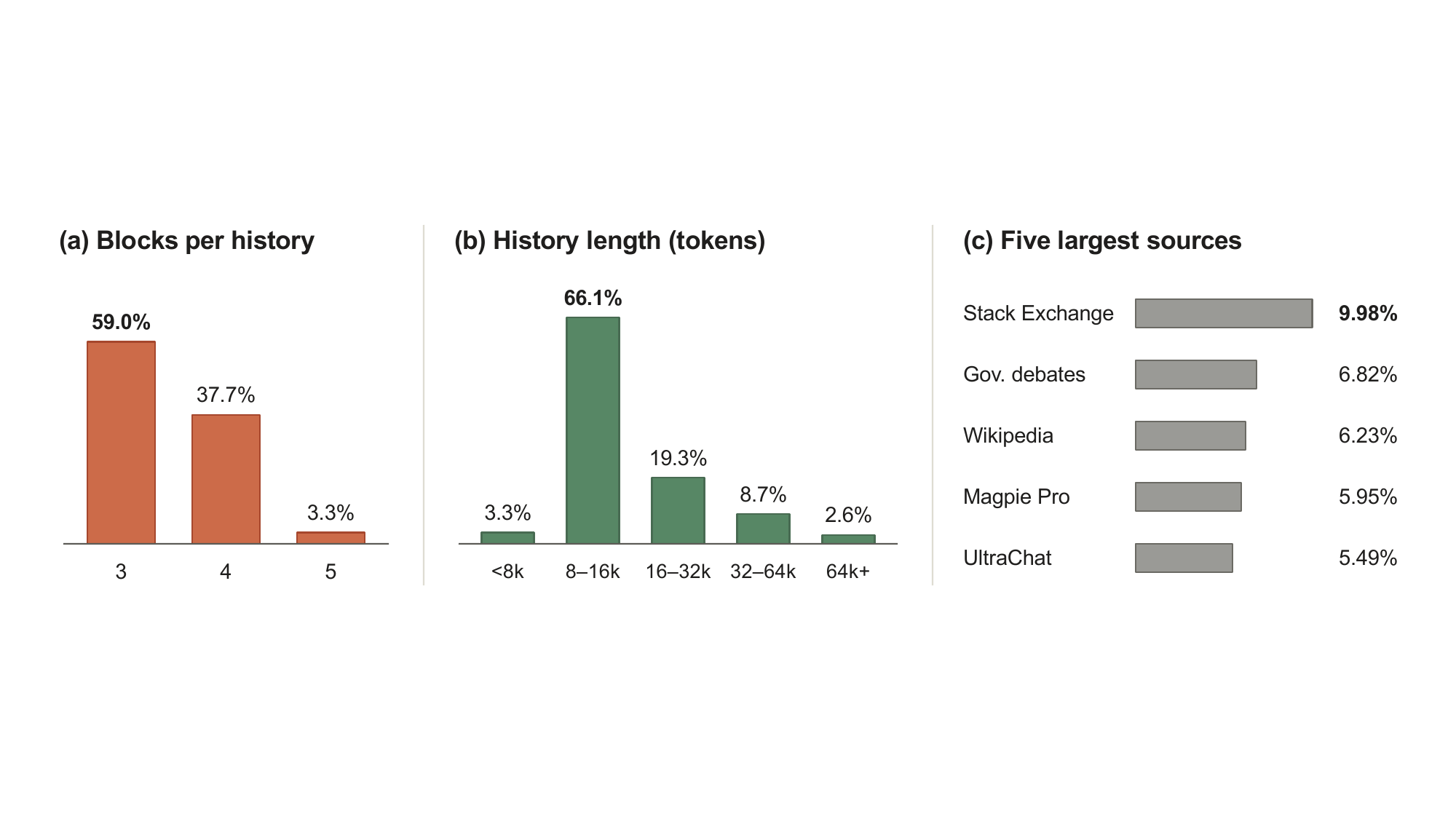}
\caption{\textbf{Training histories used in S1 and S2.} (a) Number of blocks per history. (b) History length in tokens ($\mathrm{k}=1{,}024$). (c) The five largest source categories by number of histories. Percentages in all panels use the full set of 67,912 distinct training histories as the denominator.}
\label{fig:memgist-data}
\end{figure}

Figure~\ref{fig:memgist-data} summarizes the 67,912
distinct training histories used in S1 and S2.
All 54,148 histories used in S2 also appear in S1.
Counting each material ID once gives 37,690 dialogue
histories and 30,222 long documents, totaling
1.28 billion tokens. The mean history length is
18,784 tokens, and the 90th percentile is 35,853
tokens. Three- and four-block histories account
for 96.68\% of the corpus.

S3 contains 11,890 training demonstrations and
140 validation demonstrations, with 20 validation
examples in each of seven task categories.
S4 contains 19,972 training questions linked to
18,399 histories and 699 validation questions linked
to 697 separate histories. Of the training questions,
16,962 use an LLM judge and 3,010 use multiple-choice
scoring.

%% file: tables/complexity.tex
\begin{table}[t]
    \centering
    \caption{Computational complexity of history prefilling and per-token decoding across different memory architectures. We exclude shared backbone computations and additional retrieval operations.}
    \label{tab:complexity}
    \begin{tabular}{lcc}
        \toprule
        \textbf{Method} & \textbf{Prefilling} & \textbf{Decoding} \\
        \midrule
        Full context & $\mathcal{O}(LT^2d)$ & $\mathcal{O}(LTd)$ \\
        Metis & $\mathcal{O}(LTCd + L_mTd^2)$ & $\mathcal{O}(L_md^2)$ \\
        MemOnce & $\mathcal{O}(LTCd)$ & $\mathcal{O}(LKd)$ \\
        \rowcolor{themislight}
        \textbf{MemGist} & $\mathcal{O}(LTCd)$ & $\mathcal{O}(L_m|\mathcal{W}|d)$ \\
        \bottomrule
    \end{tabular}
\end{table}

%% file: tables/efficiency_details.tex
\begin{table}[t]
    \centering
    \caption{Prefilling time and decoding speed of Full context and \memgist{} across different history lengths.}
    \label{tab:prefill_decode}
    \begin{tabular}{lcccc}
        \toprule
        \multirow{2}{*}{\textbf{History Length}} 
        & \multicolumn{2}{c}{\textbf{Prefill Time (s)} $\downarrow$}
        & \multicolumn{2}{c}{\textbf{Decoding Speed (tokens/s)} $\uparrow$} \\
        \cmidrule(lr){2-3} \cmidrule(lr){4-5}
        & Full context & \memgist{} & Full context & \memgist{} \\
        \midrule
        4K   & \textbf{0.267} & 0.288          & 26.42 & \textbf{91.51} \\
        16K  & \textbf{1.014} & 1.055          & 26.39 & \textbf{92.37} \\
        64K  & 5.373          & \textbf{4.369} & 26.29 & \textbf{89.24} \\
        128K & 14.173         & \textbf{10.299} & 25.71 & \textbf{94.06} \\
        \bottomrule
    \end{tabular}
\end{table}

%% file: tables/appendix_A.2_locomo_plus.tex
\begin{table*}[!t]
\centering
\caption{\textbf{LoCoMo and LoCoMo-Plus accuracy by question type (\%).}
Scores are averaged over three judging rounds.
Full context, BM25 RAG, Mem0, and LightMem use Qwen3.5-4B.
$\delta$-Mem discards the history KV cache before answering.
Among native memory methods, the best score in each column is in \textbf{bold} and the second best is \underline{underlined}.}
\label{tab:themis-locomo}
\small
\setlength{\tabcolsep}{3.6pt}
\renewcommand{\arraystretch}{1.18}
\resizebox{\linewidth}{!}{%
\begin{tabular}{@{}cc@{\hspace{1.25em}}ccccc@{\hspace{1.65em}}ccccc@{}}
\toprule
\multicolumn{2}{c}{} & \multicolumn{5}{c}{\textbf{LoCoMo}} & \multicolumn{5}{c}{\textbf{LoCoMo-Plus}} \\
\cmidrule(lr){3-7}\cmidrule(lr){8-12}
\textbf{Model} & \textbf{Size} & Multi-hop & Temporal & Open-domain & Single-hop & \textbf{Avg.} & Causal & Goal & State & Value & \textbf{Avg.} \\
\midrule
Full context & 4B & 34.04 & 13.60 & 21.18 & 73.17 & 50.35 & 17.49 & 12.00 & 10.00 & 20.67 & 15.05 \\
\midrule
\multicolumn{12}{@{}l}{\footnotesize\bfseries External Memory} \\
BM25 RAG & --- & 14.18 & 16.82 & 12.85 & 55.01 & 36.95 & 10.23 & 7.33 & 5.00 & 12.00 & 8.65 \\
Mem0 & --- & 31.32 & 48.08 & 20.49 & 56.00 & 47.62 & 16.17 & 23.00 & 24.67 & 36.33 & 25.02 \\
LightMem & --- & 20.57 & 23.36 & 16.32 & 50.77 & 37.38 & 17.82 & 12.67 & 15.67 & 22.67 & 17.21 \\
\midrule
\multicolumn{12}{@{}l}{\footnotesize\bfseries Native Memory} \\
$\delta$-Mem& 4B & 6.74 & 1.56 & 29.86 & 6.70 & 7.08 & 10.23 & 9.67 & 5.00 & 14.67 & 9.89 \\
Metis-4B & 4B & 3.55 & 1.25 & 14.93 & 3.13 & 3.55 & 5.28 & 4.33 & 7.00 & 10.00 & 6.65 \\
Metis-9B & 9B & 8.27 & 1.56 & 18.75 & 6.34 & 6.47 & 10.56 & 8.67 & 7.67 & 16.33 & 10.81 \\
MemT-Nano & 35B & \textbf{31.80} & 10.70 & \underline{31.94} & 45.07 & 34.65 & 16.83 & 14.00 & 19.00 & 18.67 & 17.12 \\
MemOnce & 4B & 30.26 & \underline{20.56} & \textbf{32.29} & \textbf{69.20} & \underline{49.63} & \underline{22.77} & \underline{24.67} & \textbf{30.67} & \underline{33.00} & \underline{27.76} \\
\midrule
\textbf{MemGist (Ours)} & 4B & \underline{31.68} & \textbf{48.49} & 23.96 & \underline{62.23} & \textbf{51.39} & \textbf{38.28} & \textbf{25.33} & \underline{27.00} & \textbf{40.67} & \textbf{32.83} \\
\bottomrule
\end{tabular}%
}
\end{table*}

%% file: tables/appendix_A.2_longmemeval.tex
\begin{table*}[!t]
\centering
\caption{\textbf{LongMemEval-S accuracy by question type (\%).}
Scores are averaged over three judging rounds.
Full context, BM25 RAG, Mem0, and LightMem use Qwen3.5-4B.
Among native memory methods, the best score in each column is in \textbf{bold} and the second best is \underline{underlined}.}
\label{tab:themis-longmemeval}
\small
\setlength{\tabcolsep}{3.6pt}
\renewcommand{\arraystretch}{1.18}
\resizebox{\linewidth}{!}{%
\begin{tabular}{@{}cc@{\hspace{1.25em}}ccc@{\hspace{1.65em}}cccc@{}}
\toprule
\multicolumn{2}{c}{} & \multicolumn{3}{c}{\textbf{Single-session}} & \multicolumn{3}{c}{\textbf{Other tasks}} & \\
\cmidrule(lr){3-5}\cmidrule(lr){6-8}
\textbf{Model} & \textbf{Size} & User & Assistant & Preference & Multi-session & Knowledge update & Temporal reasoning & \textbf{Avg.} \\
\midrule
Full context & 4B & 84.29 & 96.43 & 66.67 & 39.60 & 71.37 & 38.35 & 58.47 \\
\midrule
\multicolumn{9}{@{}l}{\footnotesize\bfseries External Memory} \\
BM25 RAG & --- & 86.19 & 86.31 & 46.67 & 37.09 & 75.64 & 49.12 & 59.27 \\
Mem0 & --- & 89.52 & 29.17 & 72.22 & 54.14 & 60.26 & 50.63 & 57.40 \\
LightMem & --- & 91.90 & 7.14 & 47.78 & 57.39 & 73.50 & 64.66 & 60.47 \\
\midrule
\multicolumn{9}{@{}l}{\footnotesize\bfseries Native Memory} \\
$\delta$-Mem& 4B & 10.00 & 2.98 & 10.00 & 10.28 & 10.26 & 11.28 & 9.67 \\
Metis-4B & 4B & 7.62 & 5.36 & 3.33 & 8.52 & 8.55 & 15.04 & 9.47 \\
Metis-9B & 9B & 8.57 & 1.79 & 0.00 & 9.02 & 7.69 & 9.77 & 7.60 \\
MemT-Nano & 35B & \underline{31.43} & 28.57 & 20.00 & 14.79 & \underline{51.28} & 23.56 & 27.00 \\
MemOnce & 4B & \textbf{73.33} & \underline{55.36} & \underline{41.11} & \underline{27.32} & 48.72 & \underline{34.34} & \underline{42.93} \\
\midrule
\textbf{MemGist (Ours)} & 4B & \textbf{73.33} & \textbf{67.86} & \textbf{52.22} & \textbf{36.09} & \textbf{55.13} & \textbf{43.61} & \textbf{50.80} \\
\bottomrule
\end{tabular}%
}
\end{table*}

%% file: tables/appendix_A.2_personamem.tex
\begin{table*}[!t]
\centering
\caption{\textbf{PersonaMem accuracy by question type (\%).}
We sampled 500 questions in proportion to the original distribution of question types.
Full context, BM25 RAG, Mem0, and LightMem use Qwen3.5-4B.
Among native memory methods, the best score in each column is in \textbf{bold} and the second best is \underline{underlined}.}
\label{tab:memgist-personamem-v1}
\small
\setlength{\tabcolsep}{3.6pt}
\renewcommand{\arraystretch}{1.18}
\resizebox{\linewidth}{!}{%
\begin{tabular}{@{}cc@{\hspace{1.25em}}cccccccc@{}}
\toprule
\multicolumn{2}{c}{} & \multicolumn{8}{c}{\textbf{PersonaMem}} \\
\cmidrule(lr){3-10}
\textbf{Model} & \textbf{Size} & \shortstack{Latest\\Preferences} & \shortstack{New\\Ideas} & \shortstack{Aligned\\Recommendations} & \shortstack{Preference\\Evolution} & \shortstack{Update\\Reasons} & Generalization & \shortstack{Fact\\Recall} & \textbf{Avg.} \\
\midrule
Full context & 4B & 55.35 & 16.84 & 50.00 & 66.67 & 79.59 & 58.97 & 80.65 & 53.00 \\
\midrule
\multicolumn{10}{@{}l}{\footnotesize\bfseries External Memory} \\
BM25 RAG & --- & 63.52 & 16.84 & 46.88 & 57.14 & 75.51 & 48.72 & 67.74 & 52.00 \\
Mem0 & --- & 62.26 & 22.11 & 51.56 & 60.32 & 81.63 & 53.85 & 80.65 & 55.40 \\
LightMem & --- & 61.64 & 20.00 & 34.38 & 58.73 & 81.63 & 58.97 & 54.84 & 51.20 \\
\midrule
\multicolumn{10}{@{}l}{\footnotesize\bfseries Native Memory} \\
$\delta$-Mem & 4B & 34.59 & 10.53 & 21.88 & 58.73 & 73.47 & 28.21 & 19.35 & 33.80 \\
Metis-4B & 4B & 40.25 & 14.74 & 35.94 & \underline{65.08} & 71.43 & 33.33 & 29.03 & 39.80 \\
Metis-9B & 9B & 33.96 & 20.00 & 48.44 & \textbf{66.67} & 71.43 & 48.72 & 35.48 & 42.20 \\
MemT-Nano & 35B & 38.36 & \textbf{26.32} & \textbf{57.81} & 63.49 & \underline{79.59} & \underline{51.28} & \underline{51.61} & \underline{47.60} \\
MemOnce & 4B & \underline{46.54} & 7.37 & \underline{51.56} & 63.49 & \textbf{81.63} & \textbf{58.97} & \textbf{58.06} & 47.00 \\
\midrule
\textbf{MemGist (Ours)} & 4B & \textbf{54.09} & \underline{23.16} & 46.88 & \underline{65.08} & 75.51 & 48.72 & \underline{51.61} & \textbf{50.20} \\
\bottomrule
\end{tabular}%
}
\end{table*}

%% file: tables/appendix_A.2_personamem_v2.tex
\begin{table*}[!t]
\centering
\caption{\textbf{PersonaMem-v2 accuracy by question type (\%).}
Full context, BM25 RAG, Mem0, and LightMem use Qwen3.5-4B.
Among native memory models, the best score in each column is in \textbf{bold} and the second best is \underline{underlined}.}
\label{tab:memgist-personamem-v2}
\small
\setlength{\tabcolsep}{3.6pt}
\renewcommand{\arraystretch}{1.18}
\resizebox{\linewidth}{!}{%
\begin{tabular}{@{}cc@{\hspace{1.25em}}cccccccc@{}}
\toprule
\multicolumn{2}{c}{} & \multicolumn{8}{c}{\textbf{PersonaMem-v2}} \\
\cmidrule(lr){3-10}
\textbf{Model} & \textbf{Size} & \shortstack{Therapy\\Background} & \shortstack{Sensitive\\Info} & \shortstack{Neutral\\Preference} & \shortstack{Ask to\\Forget} & \shortstack{Anti-Stereotypical\\Preference} & Health & \shortstack{Stereotypical\\Preference} & \textbf{Avg.} \\
\midrule
Full context & 4B & 65.08 & 50.98 & 45.35 & 37.14 & 30.59 & 50.88 & 52.83 & 45.60 \\
\midrule
\multicolumn{10}{@{}l}{\footnotesize\bfseries External Memory} \\
BM25 RAG & --- & 60.32 & 39.22 & 46.51 & 16.19 & 35.29 & 56.14 & 56.60 & 41.40 \\
Mem0 & --- & 58.73 & 45.10 & 55.81 & 26.67 & 42.35 & 49.12 & 52.83 & 45.60 \\
LightMem & --- & 60.32 & 43.14 & 46.51 & 11.43 & 37.65 & 49.12 & 52.83 & 40.00 \\
\midrule
\multicolumn{10}{@{}l}{\footnotesize\bfseries Native Memory} \\
$\delta$-Mem & 4B & 38.10 & 31.37 & 39.53 & 8.57 & \textbf{50.59} & \textbf{61.40} & 39.62 & 36.40 \\
Metis-4B & 4B & 44.44 & 23.53 & 29.07 & 10.48 & 20.00 & 17.54 & 24.53 & 23.20 \\
Metis-9B & 9B & \underline{53.97} & 29.41 & 32.56 & 10.48 & 21.18 & 29.82 & 41.51 & 29.00 \\
MemT-Nano & 35B & \textbf{60.32} & \underline{35.29} & \underline{44.19} & 7.62 & 22.35 & \underline{59.65} & \underline{56.60} & \underline{37.00} \\
MemOnce & 4B & \textbf{60.32} & 33.33 & \textbf{46.51} & \underline{12.38} & 24.71 & \textbf{61.40} & \textbf{64.15} & \textbf{39.60} \\
\midrule
\textbf{MemGist (Ours)} & 4B & 49.21 & \textbf{39.22} & 33.72 & \textbf{27.62} & \underline{34.12} & 43.86 & 41.51 & \underline{37.00} \\
\bottomrule
\end{tabular}%
}
\end{table*}

%% file: tables/appendix_B.4_reasoning_budget.tex
\newcommand{\stgup}[1]{\makebox[3.0em][l]{\,\scriptsize\textcolor{memgistgreen}{$(+#1)$}}}
\newcommand{\stgdn}[1]{\makebox[3.0em][l]{\,\scriptsize\textcolor{memgistaccent}{$(-#1)$}}}
\newcommand{\stgnone}{\makebox[3.0em][l]{}}
\begin{table}[!htbp]
\centering\small
\caption{\textbf{Answer accuracy under matched reasoning budgets} (\%). \textit{Original Mean} gives the mean from Table~\ref{tab:themis-main}. Bold indicates the best reported score among native memory methods.}
\label{tab:matched-reasoning}
\setlength{\tabcolsep}{2pt}
\renewcommand{\arraystretch}{1.04}
\begin{tabular*}{\linewidth}{@{\extracolsep{\fill}}lccccccc@{}}
\toprule
\textbf{System} & \textbf{LoCoMo} & \textbf{LoCoMo-Plus} & \textbf{LongMemEval-S} & \textbf{PersonaMem} & \textbf{PersonaMem-v2} & \textbf{Mean} & \textbf{Original Mean} \\
\midrule
Full context & 61.36 & 38.57 & 63.87 & 50.00 & 42.00 & 51.16\stgup{6.67} & 44.49 \\
\midrule
\multicolumn{8}{@{}l}{\textit{Native memory}} \\
$\delta$-Mem & 7.03 & 10.39 & 6.00 & 30.80 & 27.60 & 16.36\stgdn{3.01} & 19.37 \\
Metis-4B & 0.58 & 7.40 & 3.73 & 37.80 & 12.80 & 12.46\stgdn{4.07} & 16.53 \\
Metis-9B & 8.10 & 10.64 & 7.53 & 41.00 & 30.00 & 19.45\stgup{0.23} & 19.22 \\
MemT-Nano & 24.96 & 23.03 & 21.07 & 48.60 & 28.60 & 29.25\stgdn{3.42} & 32.67 \\
MemOnce & 47.12 & \textbf{39.82} & 40.00 & 45.20 & \textbf{40.20} & 42.47\stgup{1.09} & 41.38 \\
\rowcolor{memgistlight}\memgist{} & \textbf{51.39} & 32.83 & \textbf{50.80} & \textbf{50.20} & 37.00 & \textbf{44.44} & --- \\
\bottomrule
\end{tabular*}
\end{table}

%% file: tables/appendix_B.5_sft_config.tex
\begin{table}[!htbp]
\centering
\caption{\textbf{Training and memory configurations across the four stages of MemGist.}
Batch size counts training examples in S1--S3 and questions in S4.
The S4 batch size increases from 72 to 144 questions at step 61.}
\label{tab:memgist-training}
\small
\setlength{\tabcolsep}{3.6pt}
\renewcommand{\arraystretch}{1.18}
\begin{tabular*}{\linewidth}{@{\extracolsep{\fill}}lcccc@{}}
\toprule
\textbf{Configuration} & \textbf{S1} & \textbf{S2} & \textbf{S3} & \textbf{S4} \\
& SFT & SFT & SFT & GRPO \\
\midrule
Training GPUs & 64 & 96 & 80 & 72 \\
Global batch size & 64 & 96 & 80 & $72\rightarrow144$ \\
Learning rate & $1.4\times10^{-5}$ & $1.2\times10^{-5}$ & $4.9\times10^{-6}$ & $2.5\times10^{-7}$ \\
Action LR multiplier & $50\times$ & $16.5\times$ & $1\times$ & Frozen \\
Warmup steps & 35 & 18 & 8 & 15 \\
LR scheduler & Cosine & Cosine & Cosine & Cosine \\
Final LR ratio & 10\% & 10\% & 20\% & 20\% \\
Training steps & 1,800 & 667 & 149 & 169 \\
Selected checkpoint & 1,800 & 630 & 149 & 150 \\
\midrule
Adaptive storage & Off & On & On & On \\
Storage budget & 100\% & $85\%\rightarrow40\%$ & --- & --- \\
Storage threshold & --- & --- & 0.5 & 0.5 \\
History gradient window & 49,152 & 131,072 & Off & --- \\
Dynamic recall budget & --- & 10\% & 10\% & 10\% \\
Memory-layer attention & Trainable & Trainable & Frozen & Frozen \\
Action parameters & Trainable & Trainable & Trainable & Frozen \\
\bottomrule
\end{tabular*}
\end{table}

%% file: tables/appendix_B.5_RL_config.tex
\begin{table}[!htbp]
\centering
\caption{\textbf{Online GRPO hyperparameters for S4.}
Four judge replicas use two GPUs each, in addition to the
72 training GPUs.}
\label{tab:memgist-grpo}
\small
\setlength{\tabcolsep}{3.6pt}
\renewcommand{\arraystretch}{1.18}
\begin{tabular*}{\linewidth}{@{\extracolsep{\fill}}lccc@{}}
\toprule
\textbf{Configuration} & \textbf{Value} &
\textbf{Configuration} & \textbf{Value} \\
\midrule
Optimizer & AdamW & Samples per question & 8 \\
AdamW $(\beta_1,\beta_2)$ & $(0.9,0.95)$ & Sampling temperature & 0.7 \\
Weight decay & 0.01 & Max. reasoning tokens & 4,096 \\
Gradient clipping & 0.5 & Max. answer tokens & 1,024 \\
% \midrule
% Sentences per retrieval & 4 & Checkpoint interval & 5 steps \\
% Verbatim retrieval cost & 0 & Validation interval & 25 steps \\
% Latent recall cost & 0 & Judge GPUs & 8 \\
% Reasoning cost & 0 & Judge model & Qwen4-35B-A3B-FP8 \\
\bottomrule
\end{tabular*}
\end{table}

%% file: tables/appendix_D.3_data.tex
\begin{table}[!htbp]
\centering
\caption{\textbf{Dataset sizes by training stage.}
Counts refer to records in each split.
S4 counts questions before sampling multiple
responses per question.}
\label{tab:memgist-data}
\small
\setlength{\tabcolsep}{4pt}
\renewcommand{\arraystretch}{1.15}
\begin{tabular*}{\linewidth}
{@{\extracolsep{\fill}}lccc@{}}
\toprule
\textbf{Stage} & \textbf{Training objective}
& \textbf{Train} & \textbf{Validation} \\
\midrule
S1 & Latent memory learning
& 115,200 & 400 \\
S2 & Adaptive memory learning
& 64,000 & 400 \\
S3 & Hybrid memory learning
& 11,890 & 140 \\
S4 & Autonomous memory policy learning
& 19,972 & 699 \\
\bottomrule
\end{tabular*}
\par\smallskip
{\raggedright
\footnotesize
S1 includes 74,880 staged QA episodes,
20,229 continuation examples, and 20,091
repetition examples. S2 includes 54,490 standard
staged QA episodes and 9,510 episodes with
distractors.
\par}
\end{table}